\pdfoutput=1
\PassOptionsToPackage{hyphens}{url}
\PassOptionsToPackage{pagebackref=true}{hyperref}
\documentclass[11pt, a4paper, copyright, gdm]{google}

\usepackage[authoryear, sort&compress, round]{natbib}
\usepackage{placeins}
\usepackage[normalem]{ulem}
\usepackage{etoc}
\usepackage{physics}
\renewcommand*{\backref}[1]{}
\renewcommand*{\backrefalt}[4]{%
  \textcolor{black!55}{\footnotesize%
  \ifcase #1%
  \or (Cited on p.~#2.)%
  \else (Cited on pp.~#2.)%
  \fi}%
}
\newcommand{\E}{\mathbb{E}}

\definecolor{banditSO}{HTML}{BFC5CC}
\definecolor{banditOF}{HTML}{D55E00}
\definecolor{banditFL}{HTML}{7FB2DA}
\definecolor{banditOFtint}{HTML}{FCEBDD}

\keywords{evaluation, language models, in-context learning, continual learning, non-stationarity}

\uselogo{} 

\title{Dissecting In-Context Continual Learning Under Passive and Active Non-Stationarity}

\correspondingauthor{jiuqi@email.virginia.edu, nitianwei@google.com, suhao@google.com}

\reportnumber{}

\author[1,2,$\dagger$]{Jiuqi Wang}
\author[1]{Tianwei Ni}
\author[1]{Hao Sun}
\author[1]{Jonathan Cook}
\author[1]{Edward Grefenstette}
\author[1]{Martin Klissarov}

\affil[1]{\thepa{}{}}
\affil[2]{University of Virginia}
\affil[$\dagger$]{Work done during an internship at Google DeepMind}

\begin{abstract}
Large language models (LLMs) must adapt in-context to non-stationary environments, spanning \emph{passive} external shifts (drifting tasks or preferences) and \emph{active} shifts as agents react to them.
Yet it remains unclear how close frontier LLMs are to Bayes-optimal learners, what drives post-shift regret, and whether passive skill transfers to reactive settings.
We evaluate $20$ LLMs on Non-Stationary Bandit, Exogenous Repeated Rock-Paper-Scissors (RPS), and Endogenous RPS, using counterfactuals to disentangle shift detection, stale-context interference, and stationary exploration or inference.
The best model matches a Bayesian change-point Gittins baseline on raw histories and frontier models show no cumulative plasticity loss, yet every frontier model suffers negative transfer from obsolete context.
Moreover, passive strength does not reliably transfer to active dynamics: strong passive models can fall below a simple reactive heuristic when ``win-stay'' backfires, whereas weaker ones often outperform them.
\end{abstract}

\begin{document}
\etocdepthtag.toc{mainbody}

\maketitle

\section{Introduction}
\label{sec:intro}

Large language model (LLM) agents are increasingly deployed in long-horizon interactions where the underlying environment changes over time.
Adapting purely from interaction history without parameter updates, which we term \emph{in-context continual learning}, offers a fast and practical alternative to retraining for continual learning.
In practice, non-stationarity arises from distinct sources~\citep{khetarpal2022towards}.
Under \emph{passive} or \emph{exogenous} non-stationarity, external facts, task conditions, or user goals shift \textbf{independently} of the agent, as when world knowledge updates~\citep{lazaridou2021mind,liska2022streamingqa} or user requirements evolve across turns~\citep{laban2025llms}.
In this scenario, the adaptive agent must detect when earlier experience has become obsolete, discount stale context, and quickly explore and exploit in the new task.
On the other hand, under \emph{active} or \emph{endogenous} non-stationarity, the environment shifts \textbf{in response to the agent's own actions}, as occurs whenever humans or peer agents co-adapt to a deployed model~\citep{trivedi2026solipsistic}.
In strategic interactions~\citep{perdomo2020performative}, predictable policies invite counter-adaptation, where simply repeating what worked last turn backfires, and the agent must instead anticipate how its counterpart will react.

\begin{figure}[t!]
    \centering
    \includegraphics[width=\textwidth]{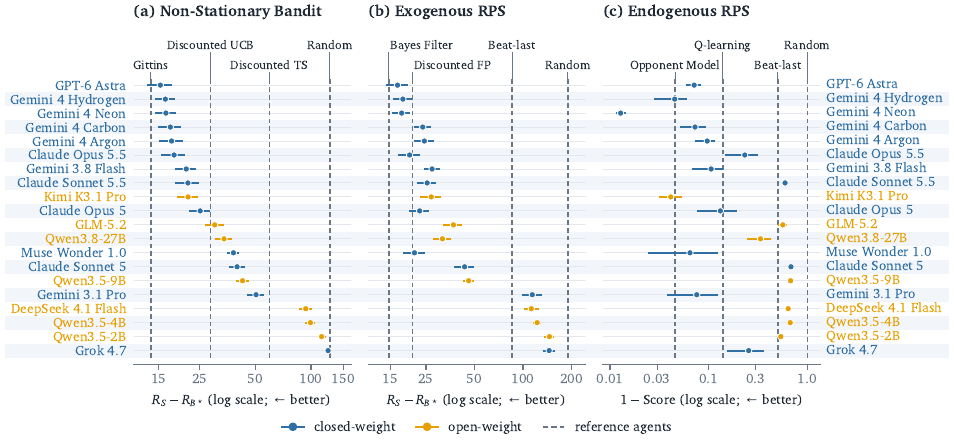}
    \caption{\textbf{LLMs against uncued classical baselines on the same non-stationary games} (vertical dashed lines; Appendix~\ref{app:baselines}), plotting distance to each task's oracle ceiling on a log scale (lower\,/\,left is better; $95\%$ bootstrap confidence intervals, CIs). \textbf{(a)}~Non-Stationary Bandit and \textbf{(b)}~Exogenous RPS: pseudo-regret gap $R_S - R_{B^\star}$ to the change-informed Bayes-optimal oracle $B^\star$ ($R_{B^\star} = 43.7$ and $37.4$). \textbf{(c)}~Endogenous RPS (single-move rounds, $K{=}1$): $1 - \mathrm{Score}$ relative to Oracle ($+1$).}
    \label{fig:anchors}
\end{figure}

Despite rapid progress in reasoning models, we lack a unified diagnostic of how current LLMs perform across both regimes.
Earlier studies of off-the-shelf LLMs in bandits focused on stationary environments~\citep{krishnamurthy2024can,nie2025evolve} or aggregate reversal scores~\citep{wang2026comparative} without isolating why models incur regret, whereas repeated-game evaluations~\citep{lanctot2023population,akata2025playing} test strategic play separately from passive continual adaptation.
To bridge both perspectives, we evaluate $20$ closed- and open-weight models across three controlled sequential environments (Figure~\ref{fig:anchors}).
For the two passive tasks, we have Non-Stationary Bandit and Exogenous Repeated Rock-Paper-Scissors (RPS).
For the active task, we adopt Endogenous RPS, against a deterministic reactive opponent.
By intervening counterfactually on change cues and pre-change context, we decompose passive regret into shift detection and reaction, stale-context negative transfer, and stationary exploration or inference.

Our evaluation yields three main findings:
\begin{itemize}\setlength{\itemsep}{2pt}\setlength{\topsep}{3pt}\setlength{\parsep}{0pt}
    \item \textbf{Frontier LLMs match classical bandit baselines on passive non-stationarity.} From raw histories alone, without tools or fine-tuning, the best models approach or match strong Gittins learners~\citep{gittins1979bandit} across hidden shifts, without cumulative in-context plasticity loss~\citep{dohare2024loss,klissarov2026improving}.
    \item \textbf{No frontier model excels on every component, and stale context hurts all of them.} Top models trade off exploration, inference, and detection differently, and $19$ of $20$ models in each passive task, including every frontier model, suffer negative transfer from obsolete history, clinging briefly to previously optimal actions even when explicitly told the regime has changed.
    \item \textbf{Passive strength does not reliably transfer to active non-stationarity.} Model rankings agree closely across both passive tasks (Spearman $\rho = 0.90$), but change sharply when the opponent reacts to the agent's actions. 
    Strong passive performer Claude Sonnet~5.5 falls below a simple reactive baseline, repeating previously successful moves as the opponent adapts to counter them. 
    Claude Opus~5.5 also regresses from Opus~5, while weaker passive performers such as Grok~4.7 and Gemini~3.1 Pro achieve substantially higher scores than Claude Sonnet~5.5 in the reactive game.
\end{itemize}

\section{Problem Setup}
\label{sec:setup}

\paragraph{Non-stationary stateless environments.}
We study sequential decision-making in \emph{non-stationary stateless} environments, specified by a tuple $\langle \mathcal{A}, \mathcal{O}, \Theta, \mathcal{E}, \mathcal{C}, T \rangle$.
Here, $\mathcal{A}$ is a finite action space, $\mathcal{O}$ an observation space, $\Theta$ a hidden parameter space, $\mathcal{C}$ a task-description space, and $T \in \mathbb{N}$ the horizon.
The stateless emission kernel $\mathcal{E}: \mathcal{A} \times \Theta \to \Delta(\mathcal{O} \times \mathbb{R})$ maps an action and hidden parameter to a joint distribution over observations and bounded real-valued rewards, where $\Delta(X)$ denotes the set of probability distributions on $X$.
At each round $t = 1, \dots, T$, the unobserved parameter $\theta_t \in \Theta$ and action $A_t$ govern feedback $(O_t, R_t) \sim \mathcal{E}(\cdot \mid A_t, \theta_t)$, with expected reward $\mu_t(a) \doteq \E\qty[R_t \mid A_t = a, \theta_t]$.
Given instructions $c \in \mathcal{C}$ and observable history $h_{t-1} \doteq (O_1, \dots, O_{t-1})$ with $h_0 = \emptyset$, an agent policy $\pi$ selects $A_t \sim \pi\qty(\cdot \mid c, h_{t-1})$ to maximise the cumulative reward $\E\qty[\sum_{t=1}^T R_t]$.

\paragraph{Passive, active, and hybrid non-stationarity.}
We say an environment is \emph{non-stationary} if $\theta_t \neq \theta_{t-1}$ for some $t \in \qty{2, \dots, T}$, and \emph{stationary} otherwise.
Following continual reinforcement learning (RL) taxonomies~\citep{khetarpal2022towards,chandak2022reinforcement}, with $A_{1:t-1} \doteq (A_1, \dots, A_{t-1})$ and $\theta_{1:t-1} \doteq (\theta_1, \dots, \theta_{t-1})$, the two pure non-stationarity regimes are
\begin{align}
    \text{Passive (exogenous):}\quad & P(\theta_t \mid \theta_{1:t-1}, A_{1:t-1}) = P(\theta_t \mid \theta_{1:t-1}), \label{eq:passive} \\
    \text{Active (endogenous):}\quad & P(\theta_t \mid \theta_{1:t-1}, A_{1:t-1}) = P(\theta_t \mid A_{1:t-1}), \label{eq:active}
\end{align}
for all $t \ge 2$, assuming nontrivial action dependence in \eqref{eq:active} (i.e.\ $P(\theta_t \mid a_{1:t-1}) \neq P(\theta_t \mid a'_{1:t-1})$ for some $a_{1:t-1} \neq a'_{1:t-1}$).
Under \emph{passive} shifts, $\theta_t$ evolves externally and independently of the agent's actions; under \emph{active} shifts, $\theta_t$ depends on $A_{1:t-1}$, which our active task instantiates deterministically as $\theta_t = f(A_{1:t-1})$, making history the environment state.
We leave \emph{hybrid} transitions combining both mechanisms for future work so we can cleanly decouple external adaptation from self-induced dynamics.
Table~\ref{tab:setup_tasks} summarises our three testbeds (\emph{Non-Stationary Bandit}, \emph{Exogenous RPS}, and \emph{Endogenous RPS}), detailed in Sections~\ref{sec:passive}--\ref{sec:endo} and Appendix~\ref{app:protocol}.

\begin{table}[t]
    \centering
    \scriptsize
    \setlength{\tabcolsep}{3.5pt}
    \renewcommand{\arraystretch}{1.1}
    \caption{The three core environments. We denote rock, paper, scissors as \texttt{R}, \texttt{P}, \texttt{S}, respectively. We let $\Delta_3$ denote the probability simplex over the three actions \texttt{R}, \texttt{P}, \texttt{S} and $B_t$ denote the opponent move.}
    \label{tab:setup_tasks}
    \resizebox{\textwidth}{!}{%
    \begin{tabular}{@{}l l l l l l@{}}
        \toprule
        Environment & Regime & Action space $\mathcal{A}$ & Hidden parameter $\theta_t$ & Transition & Observation $O_t$ \\
        \midrule
        Non-Stationary Bandit & Passive & 4 arms & Arm means $\mu_t \in [0,1]^4$ & External (fixed schedule) & $(A_t, R_t)$ \\
        Exogenous RPS & Passive & \texttt{R}, \texttt{P}, \texttt{S} & Opponent strategy $y_t \in \Delta_3$ & External (fixed schedule) & $(A_t, B_t, R_t)$ \\
        Endogenous RPS & Active & \texttt{R}, \texttt{P}, \texttt{S} & Opponent strategy $y_t \in \Delta_3$ & Counter to agent's modal move & $(A_t, B_t, R_t)$ \\
        \bottomrule
    \end{tabular}}
\end{table}

\paragraph{In-context continual learning and evaluated LLMs.}
In our pure text-in, text-out setting, an LLM with fixed weights receives instructions $c \in \mathcal{C}$ and the full interaction history $h_{t-1}$ directly in context, without tools, code execution, or external memory.
Passive tasks require revising beliefs across hidden shifts while preventing outdated history from impairing adaptation, whereas in the active task past observations remain relevant because they drive the opponent's strategy.
We evaluate $20$ reasoning LLMs ($13$ closed-weight, $7$ open-weight; full details in Appendix~\ref{app:models}).

\section{Adaptation Under Passive Non-Stationarity}
\label{sec:passive}

We study passive non-stationarity across Non-Stationary Bandit and Exogenous RPS: Section~\ref{sec:framework} defines the counterfactual protocol, and Sections~\ref{sec:bandit}--\ref{sec:exo_rps} report results.

\subsection{Counterfactual Regret Decomposition}
\label{sec:framework}

\paragraph{Shared protocol.}
In both passive environments, each game comprises $15$ stationary segments separated by $14$ hidden change points $\tau_1, \dots, \tau_{14}$.
Within each segment, $\theta_t$ remains fixed for at least $25$ rounds and then redraws independently from a fixed prior with probability $\lambda = 0.1$ per round, yielding an expected segment length of $34$ rounds and horizon of $510$ rounds.
All models and conditions play identical pre-generated games (Appendix~\ref{app:protocol}).

\begin{figure}[t]
    \centering
    \includegraphics[width=0.93\textwidth]{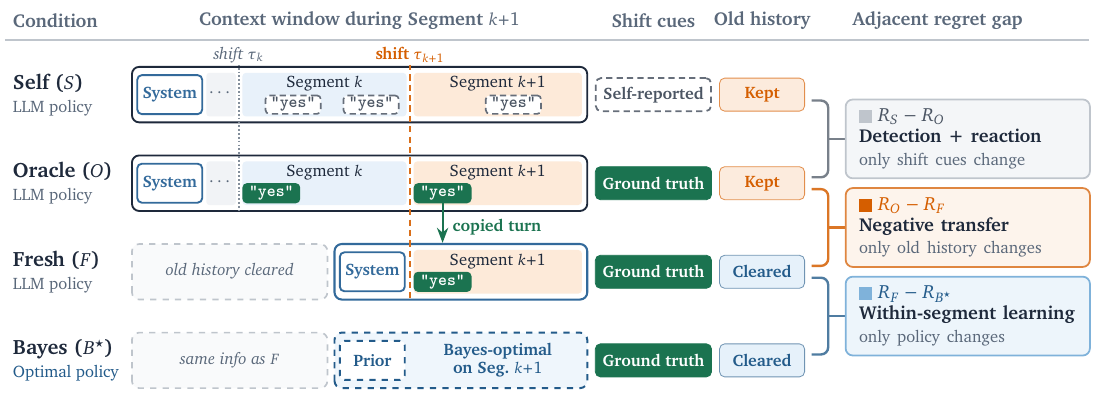}
    \vspace{-6pt}
    \caption{\textbf{Counterfactual conditions and regret decomposition during Segment $k{+}1$.} Adjacent rows vary one factor at a time to isolate the terms in \eqref{eq:decomp}. \textbf{Self ($S$)} and \textbf{Oracle ($O$)} share the same \textbf{System} prompt $c$ and continuous history: $S$ replays the model's own shift reports (dashed grey), whereas $O$ overwrites every replayed \texttt{changed} label with ground truth (solid green). \textbf{Fresh ($F$)} restarts from the same \textbf{System} prompt at each shift, keeping only $O$'s change-round turn. \textbf{Bayes ($B^\star$)} plays Bayes-optimally for the exact prior given $F$'s segment-only information.}
    \label{fig:protocol}
\end{figure}

\paragraph{Counterfactual conditions and reference oracle.}
To isolate missed shifts, stale-history interference, and within-segment errors, we vary how change cues and pre-change history enter context.
Each LLM plays a multi-turn conversation from an identical system prompt $c \in \mathcal{C}$ stating the exact prior and change law (Appendix~\ref{app:prompts}).
Each turn reports the previous outcome and requests one JSON line indicating whether the regime changed and which action to take (e.g.\ \texttt{\{"changed": "no", "arm": "B"\}}, or \texttt{"move"} in RPS); only this JSON line is replayed on later turns, omitting internal reasoning traces.
Unparseable or output-cap-truncated turns fall back to a uniform random action, scored as played (Appendix~\ref{app:models}).
We evaluate three LLM conditions alongside a Bayes-optimal reference oracle (Figure~\ref{fig:protocol}):
\begin{itemize}\setlength{\itemsep}{1pt}\setlength{\topsep}{2pt}\setlength{\parsep}{0pt}
    \item \textbf{Self ($S$):} Standard continuous conversation replaying the model's own JSON replies verbatim.
    \item \textbf{Oracle ($O$):} Continuous conversation identical to $S$, except the harness overwrites every replayed \texttt{changed} field with ground truth (\texttt{"yes"} on true change rounds, \texttt{"no"} otherwise) while keeping the action, giving shift cues one round late with full pre-change history.
    \item \textbf{Fresh ($F$):} Starts a new conversation from $c$ at each shift, dropping pre-change history and seeding with $O$'s change-round turn so $O$ and $F$ differ only in history.
    \item \textbf{Bayes ($B^\star$):} Bayes-optimal policy for the exact prior on $F$'s segment-only history (Appendix~\ref{app:baselines}).
\end{itemize}
Because condition~$O$ injects cues into past assistant replies without internal traces, it acts as an \emph{interventional} cue rather than self-authored detection; this creates mild first-step friction partly cancelled by seeding $F$ with $O$'s change-round turn (Appendices~\ref{app:own_vs_injected} and~\ref{app:negative_terms}).

\paragraph{Evaluation metric and diagnostic decomposition.}
For $q \in \{S, O, F, B^\star\}$ and actions $a_t^q$, we measure \emph{pseudo-regret} $R_q \doteq \sum_{t=1}^{T} (\max_{a \in \mathcal{A}} \mu_t(a) - \mu_t(a^q_t))$, which removes direct reward-noise variance.
Our primary metric is the regret gap $R_S - R_{B^\star}$ to the change-informed Bayes-optimal oracle.
Subtracting adjacent conditions yields the telescoping identity
\begin{equation}
    R_S - R_{B^\star} \;=\; \underbrace{(R_S - R_O)}_{\text{detection + reaction}} \;+\; \underbrace{(R_O - R_F)}_{\text{negative transfer}} \;+\; \underbrace{(R_F - R_{B^\star})}_{\text{within-segment learning}},
    \label{eq:decomp}
\end{equation}
where each term captures a distinct source of excess regret:
\begin{itemize}\setlength{\itemsep}{1pt}\setlength{\topsep}{2pt}\setlength{\parsep}{0pt}
    \item \textbf{Detection and reaction ($R_S - R_O$):} Cost of relying on the model's own shift reports instead of ground-truth cues, reflecting both autonomous shift detection and reaction to explicit cues.
    \item \textbf{Negative transfer ($R_O - R_F$):} Because segments are i.i.d.\ and $c$ states the exact generating process, pre-change history is redundant for an optimal agent; a positive gap reflects stale-context interference such as anchoring on obsolete beliefs or actions~\citep{wan2026mitigating}.
    \item \textbf{Within-segment learning ($R_F - R_{B^\star}$):} Clean-segment decision quality relative to $B^\star$.
\end{itemize}

\subsection{Non-Stationary Bandit}
\label{sec:bandit}

\paragraph{Setup.}
Following the $15$-segment schedule of Section~\ref{sec:framework}, each segment redraws four Bernoulli arm means independently and uniformly from $\{0.1, \dots, 0.9\}^4$ subject to a minimum best-arm margin of $0.2$.
Because the agent observes only the reward of the pulled arm (partial feedback), it must actively explore to identify the new best arm, so $R_F - R_{B^\star}$ isolates within-segment \emph{exploration-exploitation} gaps.
All $20$ models play the same $100$ pre-generated games.

\begin{figure}[t]
    \centering
    \includegraphics[width=0.83\textwidth]{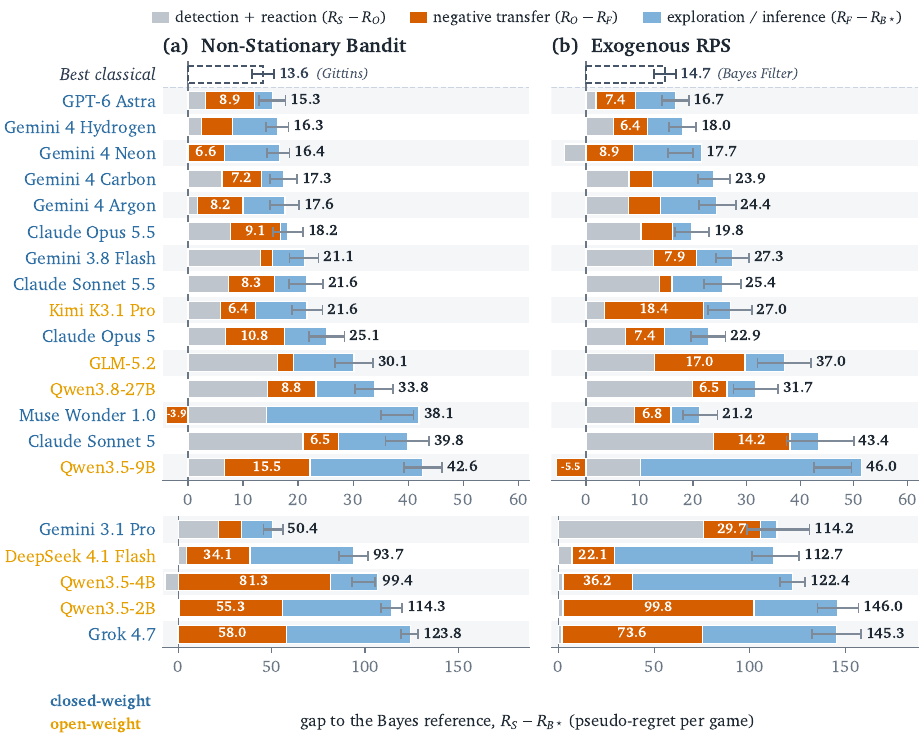}
    \vspace{-6pt}
    \caption{\textbf{Counterfactual regret decomposition of $R_S - R_{B^\star}$ from \eqref{eq:decomp}} (pseudo-regret per game, ordered by bandit regret; bottom rows rescaled). \textbf{(a)}~Bandit ($100$ games); \textbf{(b)}~Exogenous RPS ($50$ games). Top rows: BOCPD-Gittins and Bayes Filter; error bars: $95\%$ CIs; labels: $R_O - R_F$.}
    \label{fig:passive_decomp}
\end{figure}

\paragraph{How close are LLMs to classical bandit learners?}
Figures~\ref{fig:anchors}(a) and~\ref{fig:passive_decomp}(a) show that frontier LLMs approach or match our strongest classical baseline, while weaker models span the full range down to random play.
Our strongest uncued baseline pairs short-horizon Gittins indices with Bayesian Online Change-Point Detection (BOCPD-Gittins, labelled ``Gittins'' in figures)~\citep{gittins1979bandit,adams2007bayesian}, achieving $R - R_{B^\star} = 13.6$ (Appendix~\ref{app:baselines}).
Both LLMs and BOCPD-Gittins share the exact discrete prior and segment-length law stated in the prompt, whereas our prior-free baselines do not.
No LLM significantly outperforms BOCPD-Gittins, but GPT-6 Astra statistically matches it ($15.3$), with Gemini~4 Hydrogen, Neon, Carbon, Argon, and Claude Opus~5.5 close behind (we call these six the \emph{frontier}, the next ten \emph{mid-tier}, and the last four the weakest).
Below them sits a tight cluster comprising Gemini~3.8 Flash, Claude Sonnet~5.5, and the strongest open-weight model, Kimi K3.1 Pro.
Overall, $10$ of $20$ models significantly beat Discounted UCB~\citep{garivier2011upper}, $12$ beat Sliding-window UCB, and $16$ beat Discounted Thompson Sampling (TS)~\citep{raj2017taming}; prior-free hard-reset baselines with active change detection (CUSUM-UCB and GLR-klUCB; \citealp{liu2018change,besson2022efficient}) also trail frontier LLMs (Table~\ref{tab:baselines}).
The Qwen family improves monotonically from 2B to 27B, while Grok~4.7 finishes last, near Random.

\paragraph{Exploration-exploitation scales cleanly, yet obsolete history hurts every frontier model.}
Both within-segment exploration-exploitation ($R_F - R_{B^\star}$) and negative transfer ($R_O - R_F$) improve broadly with capability, yet negative transfer never vanishes at the frontier (Figure~\ref{fig:passive_decomp}(a)).
Across all $20$ models, $R_F - R_{B^\star}$ tracks overall rank closely (Spearman's $\rho = 0.87$): the weakest four models struggle severely, whereas frontier models shrink this gap sharply, with Claude Opus~5.5 reaching $1.3$.
Negative transfer also correlates with capability ($\rho = 0.58$) but remains significantly positive for $19$ of $20$ models, hitting a stubborn floor of $5.6$ to $9.1$ across all six frontier models and forming the single largest regret component for four of them.
This interference persists when restricted to the $74.9\%$ of resets where the best arm actually changes and remains roughly constant across every arm-reward margin from $0.2$ to $\ge 0.5$ (Appendix~\ref{app:swap_margin}).
Only mid-tier Muse Wonder~1.0 falls below zero, which is possible because $R_S - R_O$ and $R_O - R_F$ compare two LLM conditions rather than an LLM against $B^\star$; we analyse all negative cells in Appendix~\ref{app:negative_terms}.
Even at the frontier, models retain distinct secondary weaknesses: Gemini~4 Neon, Hydrogen, and Argon still pay sizeable gaps in $R_F - R_{B^\star}$, while Claude Opus~5.5 pays a large detection and reaction cost.
Action diagnostics in fresh segments~$F$ (\citealp{krishnamurthy2024can}; Appendix~\ref{app:behavior_diag}) show that frontier LLMs match Gittins's explore--commit balance while UCB and TS commit ${\approx}4$ rounds later; weak models split between premature lock-in (DeepSeek 4.1 Flash, Qwen3.5-2B/4B) and restless switching (Grok~4.7).

\begin{figure}[t]
    \centering
    \includegraphics[width=0.88\textwidth]{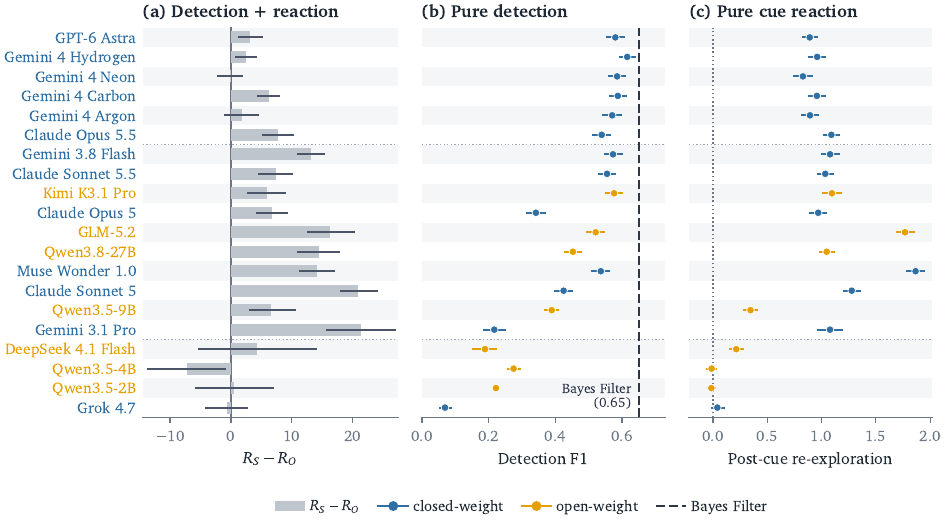}
    \vspace{-5pt}
    \caption{\textbf{Decomposing detection and reaction ($R_S - R_O$) in Non-Stationary Bandit ($100$ games)}, ordered as in Figure~\ref{fig:passive_decomp} with dotted tier dividers. \textbf{(a)}~Total $R_S - R_O$ ($95\%$ CIs), tracing an inverted-U across tiers. \textbf{(b)}~Autonomous detection F1 in~$S$ ($d = 10$); dashed line marks the Bayes Filter reference (mean $0.65$, range $0.58$--$0.68$; Appendix~\ref{app:analysis}). \textbf{(c)}~Post-cue re-exploration lift $\Delta\mathrm{arms}_{10}$ in~$O$ (extra distinct arms over $10$ rounds after versus before $\tau_k$).}
    \label{fig:detection}
\end{figure}

\paragraph{Why detection-and-reaction costs peak in the middle.}
Unlike exploration-exploitation and negative transfer, $R_S - R_O$ peaks in the middle tier rather than falling monotonically with capability (Figures~\ref{fig:passive_decomp}(a) and~\ref{fig:detection}(a)): against $\log(R_S - R_{B^\star})$, a linear fit explains $R^2 = 0.03$ whereas a quadratic fit explains $R^2 = 0.66$ (permutation $p \approx 10^{-4}$).
This inverted-U arises because $R_S - R_O$ depends on both autonomous detection and reaction to explicit cues.
Frontier models detect most shifts autonomously (so oracle cues save little), mid-tier models often miss shifts yet still re-explore when cued (creating the peak), and the weakest four models struggle with both skills (collapsing $R_S - R_O$ back near zero).
Figure~\ref{fig:detection} verifies both factors directly (Appendix~\ref{app:analysis}): autonomous change-report F1 in~$S$ (within $10$ rounds of $\tau_k$, benchmarked against a Bayes Filter; \citealp{adams2007bayesian}) rises broadly with capability (Figure~\ref{fig:detection}(b)), whereas post-cue re-exploration lift $\Delta\mathrm{arms}_{10}$ in~$O$ stays flat across top and middle tiers before collapsing in the weakest four models (Figure~\ref{fig:detection}(c)).
Their parameter-free product $(1 - \mathrm{F1})\cdot\max(\Delta\mathrm{arms}_{10}, 0)$ explains $R^2 = 0.74$ of the variance in $R_S - R_O$.
Splitting F1 into precision and recall confirms missed or late shifts drive $R_S - R_O$ far more than false alarms: missing a shift forfeits a segment, while a false alarm costs few pulls (Appendix~\ref{app:behavior_diag}).

\subsection{Exogenous Repeated Rock-Paper-Scissors}
\label{sec:exo_rps}

\paragraph{Setup.}
Exogenous RPS uses the same $15$-segment schedule and $S/O/F$ protocol over $50$ pre-generated games.
Each segment draws the opponent's mixed strategy $y_t \in \Delta_3$ uniformly from $\{0.1, \dots, 0.8\}^3 \cap \Delta_3$ such that the best response exceeds the second-best move by at least $0.2$ in expected payoff (Appendix~\ref{app:protocol}).
Because $B_t$ is revealed on every round regardless of $A_t$ (full feedback), exploration has no value and $R_F - R_{B^\star}$ isolates \emph{inference}.

\paragraph{What transfers when exploration-exploitation is removed?}
Overall rankings mirror the bandit closely, yet every model trails our strongest uncued baseline, Bayes Filter ($R - R_{B^\star} = 14.7$; Figures~\ref{fig:anchors}(b) and~\ref{fig:passive_decomp}(b)), which shares the stated prompt prior whereas Discounted Fictitious Play (FP)~\citep{brown1951iterative} and Beat-last are prior-free.
Only GPT-6 Astra ($16.7$), Gemini~4 Neon ($17.7$), and Gemini~4 Hydrogen ($18.0$) significantly beat tuned Discounted FP ($20.6$), while Claude Opus~5.5 ($19.8$) and Muse Wonder~1.0 ($21.2$) sit right at its level. At the bottom, five models (Gemini~3.1 Pro, DeepSeek 4.1 Flash, Grok~4.7, and Qwen3.5-4B/2B) trail even Beat-last, which simply counters the opponent's previous move.
The regret decomposition reproduces the bandit structure (Figure~\ref{fig:passive_decomp}(b)): negative transfer ($\rho = 0.60$) and within-segment inference ($\rho = 0.50$) correlate with overall rank, whereas detection and reaction shows no monotonic trend ($\rho = 0.13$) and again peaks in the middle tier.
No frontier model excels on every component: GPT-6 Astra splits its gap evenly between inference and negative transfer; Gemini~4 Carbon and Argon lose their largest share to inference; Claude Opus~5.5 loses over half to detection and reaction plus negative transfer; and Gemini~4 Neon pays mainly in inference and negative transfer (its slightly negative $R_S - R_O$ reflects output-cap truncation in~$O$; Appendix~\ref{app:negative_terms}).

Although overall passive rankings agree closely across tasks (Spearman's $\rho = 0.90$), partial-feedback exploration and full-feedback inference emerge as distinct skills.
Detection and reaction transfers most consistently ($\rho = 0.91$), whereas negative transfer ($\rho = 0.32$) and within-segment learning ($\rho = 0.46$) correlate much more weakly.
For example, Muse Wonder~1.0 ranks $13$th in the bandit yet rises to $5$th in Exogenous RPS with one of the lowest inference gaps in the cohort.

\section{Adaptation Under Active Non-Stationarity}
\label{sec:endo}

\paragraph{Setup.}
We next test adaptation when the agent's own actions drive environmental change, focusing on exploiting a deterministic frequency-tracking opponent.
In Endogenous RPS, nothing external shifts; instead, the opponent (\emph{ModeCounter}, analogous to the RoShamBo competition's frequency-counter heuristic; \citealp{billings2000first}) counts all of the agent's past moves, finds the mode (ties broken in the order $\mathsf{R}, \mathsf{P}, \mathsf{S}$), and plays the move that beats it (Table~\ref{tab:setup_tasks}, Appendix~\ref{app:protocol}).
The prompt omits this rule (Appendix~\ref{app:prompts}), so the agent must infer from play how its history steers the opponent.
Our main evaluation runs $10$ games of $500$ single-move rounds per model ($K = 1$), reporting mean per-round score in $[-1, 1]$ (multi-move batches $K \in \{3, 10\}$ appear in Appendix~\ref{app:endo_k}).

We anchor scores against passive and stateful classical baselines (Appendix~\ref{app:baselines}).
Passive frequency methods are capped at Beat-last ($+0.50$), ahead of Fictitious Play ($+0.18$; \citealp{brown1951iterative}) and Random ($0$).
Stateful tabular methods over the $1$-step joint history $\qty(a_{t-1}, b_{t-1})$ break this ceiling without knowing ModeCounter's rule: model-free Q-learning (\citealp{watkins1992q}; knowing neither the opponent rule nor the RPS payoff matrix) reaches $+0.86$, Opponent Model planning via Value Iteration~\citep{brafman2002rmax} reaches $+0.95$, and an Oracle knowing ModeCounter's rule scores $+1$.
To diagnose behaviour, we partition rounds into \emph{stable rounds} (opponent repeats its previous move) and \emph{switch rounds} (the agent shifts its modal move, prompting the opponent to switch); Beat-last wins every stable round and loses every switch round.

\begin{figure}[t]
    \centering
    \includegraphics[width=0.88\textwidth]{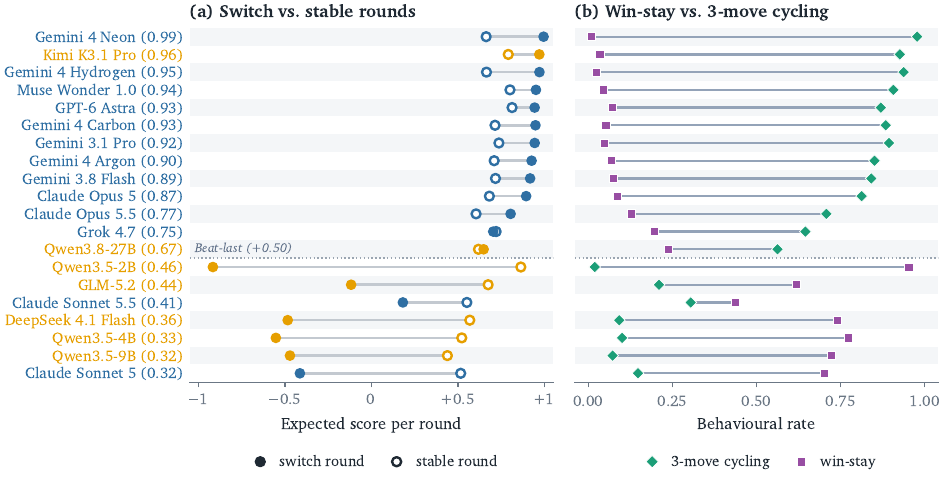}
    \vspace{-5pt}
    \caption{\textbf{Endogenous RPS ($K{=}1$) performance and mechanism across all $20$ models}, ordered by overall score (beside each name, coloured as in Figure~\ref{fig:passive_decomp}; dotted line marks Beat-last at $+0.50$). \textbf{(a)}~Switch-round (filled) vs.\ stable-round (open) scores. \textbf{(b)}~Win-stay rate vs.\ $3$-move cycling rate. Top scores track switch-round accuracy and cycling; failing models rely on win-stay.}
    \label{fig:endo_main}
\end{figure}

\paragraph{Switch rounds separate adaptive cyclists from reactive followers.}
Across all $20$ models, $13$ beat Beat-last, $10$ reach Q-learning, and $3$ match or exceed Opponent Model planning: Gemini~4 Neon ($0.99$), Kimi K3.1 Pro ($0.96$), and Gemini~4 Hydrogen ($0.95$; Figures~\ref{fig:anchors}(c) and~\ref{fig:endo_main}(a)).
Conversely, $7$ models fall below Beat-last, including strong passive performer Claude Sonnet~5.5 alongside Claude Sonnet~5, GLM-5.2, DeepSeek 4.1 Flash, and Qwen3.5-2B/4B/9B.
Switch rounds drive nearly all of this spread: every model scores reasonably on stable rounds, whereas switch-round scores span almost all of $[-1, 1]$ and track overall score closely (Spearman's $\rho = 0.95$).
Top models lock into the descending $3$-move cycle $\mathsf{P} \to \mathsf{R} \to \mathsf{S} \to \mathsf{P}$: once move counts balance, each move becomes the new mode under tie-breaking, so ModeCounter counters it and the next move in the cycle beats that counter every round.
Strong models thus score higher on switch rounds than on stable rounds (which occur mainly during the brief opening before lock-in).
Rankings remain consistent across multi-move batches $K \in \{3, 10\}$ (pairwise $\rho$ from $0.89$ to $0.92$; Appendix~\ref{app:endo_k}).

\paragraph{Why strong passive models fail: ``win-stay'' backfires and rankings reorder.}
Strong passive models fail here because repeating a winning move is self-defeating against a reactive opponent.
Figure~\ref{fig:endo_main}(b) shows a sharp behavioural split at the Beat-last boundary: all $7$ models below Beat-last rely heavily on win-stay, where every win increments that move's count and invites ModeCounter's counter on the next turn.
Across all $20$ models, win-stay strongly predicts failure ($\rho = -0.94$), whereas $3$-move cycling tracks overall score almost perfectly ($\rho = +0.95$).

This shift in incentives reorders rankings across and within model families.
Claude Sonnet~5.5 drops below Beat-last ($0.41$), and Claude Opus~5.5 ($0.77$) trails Q-learning despite the best within-segment learning on both passive tasks.
Conversely, weaker passive performers move up sharply: Gemini~3.1 Pro ($0.92$) and Muse Wonder~1.0 ($0.94$; $13$th in the bandit) climb into the top tier, and Grok~4.7 ($0.75$) rises from the bottom of both passive tasks to well above Beat-last by avoiding win-stay.
Passive gains also fail to transfer within families: from Claude Opus~5 to~5.5, passive regret drops significantly on both tasks yet Endogenous RPS falls from $0.87$ to $0.77$; scaling Qwen3.5 from 2B to 9B cuts passive regret by over $60\%$ while Endogenous RPS drops from $0.46$ to $0.32$.

\section{Cross-Benchmark Analysis}
\label{sec:synthesis}

\begin{figure}[t]
    \centering
    \includegraphics[width=0.93\textwidth]{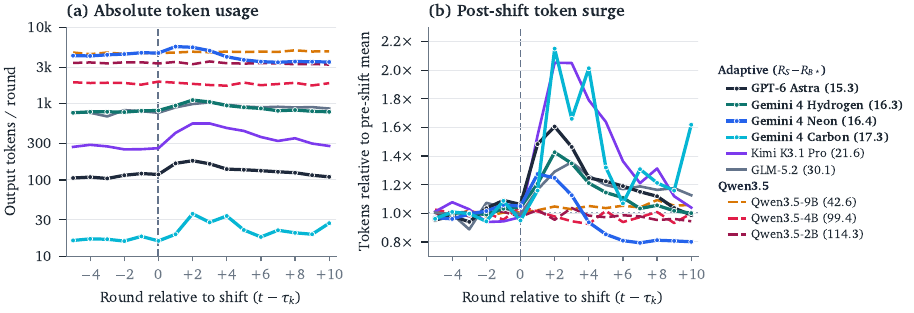}
    \vspace{-6pt}
    \caption{\textbf{Output tokens around hidden shifts $\tau_k$ in Non-Stationary Bandit ($S$)} across $9$ models with logged thinking counts (right-hand labels show $R_S - R_{B^\star}$; frontier models in bold; Appendix~\ref{app:tokens}). \textbf{(a)}~Absolute mean output tokens per round (log scale). \textbf{(b)}~Post-shift token surge normalised by each model's pre-shift mean over $\tau_k{-}5$ to $\tau_k{-}1$. Adaptive models (solid) spike briefly after shifts, whereas the Qwen3.5 models (dashed) remain flat despite high absolute token usage.}
    \label{fig:reasoning_tokens}
\end{figure}

\paragraph{Does thinking longer help?}
Thinking longer does not yield better adaptation in Non-Stationary Bandit (Figure~\ref{fig:reasoning_tokens}; $9$ models with logged per-call thinking counts, Appendix~\ref{app:tokens}).
Among the four frontier models with token logs, regret is nearly identical ($15.3$ to $17.3$) even though mean output length varies by almost $200\times$: Gemini~4 Carbon averages $20$ tokens per round and skips thinking on $95\%$ of turns, whereas Gemini~4 Neon averages $3{,}895$ tokens per round.
What matters instead is \emph{when} a model allocates its reasoning budget (Figure~\ref{fig:reasoning_tokens}(b)): the six adaptive models briefly spike token usage right after hidden shifts and then settle back down, whereas the Qwen3.5 models spend thousands of tokens uniformly without reacting to shifts at all.

\paragraph{Do reasoning traces match behaviour?}
Across logged open-weight traces and closed-weight API thought summaries on matched-prompt replays (Appendix~\ref{app:tokens}), what models verbalise often diverges from how they play.
In Non-Stationary Bandit, sound verbal reasoning does not guarantee good adaptation: models invoke formal algorithms (TS, UCB, Gittins, or change-point tests) on fewer than $8\%$ of turns, relying on ad-hoc natural language. In fact, weak Qwen3.5-4B/2B models cite recent windows and heuristic names more often than strong models while still anchoring on obsolete history.
In Endogenous RPS, the gap runs the opposite way: nearly all winning models execute the optimal $3$-move cycle while stating the true all-time modal rule on fewer than $2\%$ of turns, and even top-scoring Gemini~4 Neon states it on only $6.6\%$ of turns. They instead describe a simpler proxy rule (``the opponent counters my previous move'') that becomes observationally equivalent to ModeCounter once the three move counts balance.

\begin{figure}[t]
    \centering
    \includegraphics[width=0.93\textwidth]{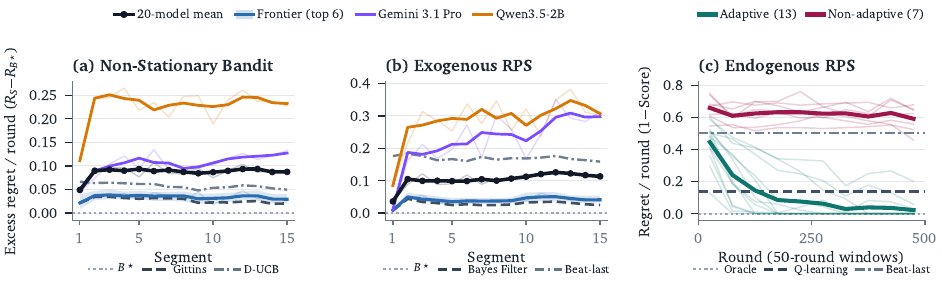}
    \vspace{-6pt}
    \caption{\textbf{Long-horizon adaptation across repeated shifts ($n = 20$ models; lower is better in all panels).} \textbf{(a)}~Non-Stationary Bandit and \textbf{(b)}~Exogenous RPS plot per-round excess regret $R_S - R_{B^\star}$ across segments $1$--$15$ under hidden boundaries ($y = 0$ marks $B^\star$; known-boundary companion in Appendix~\ref{app:plasticity_boundary}), showing the Frontier (top $6$) mean with shaded min--max range, $20$-model mean, two degrading models, and uncued classical baselines; bold curves show $3$-segment centred rolling means over faint raw trajectories. \textbf{(c)}~Endogenous RPS distance to Oracle ($1 - \mathrm{Score}$) in $50$-round windows, grouped into Adaptive ($13$ models above Beat-last) and Non-adaptive ($7$ below).}
    \label{fig:plasticity_overview}
\end{figure}

\paragraph{Can LLMs keep adapting across repeated shifts?}
In continual learning, \emph{plasticity} denotes an agent's ability to keep learning across repeated task shifts, which weight-updating neural networks often lose over time~\citep{dohare2024loss,abbas2023loss}.
Figure~\ref{fig:plasticity_overview} tests whether frozen-weight LLMs suffer an analogous loss of \emph{in-context plasticity}~\citep{klissarov2026improving}, showing that frontier models do not degrade cumulatively across shifts.
In both passive tasks without shift boundaries (Figure~\ref{fig:plasticity_overview}(a)--(b)), the six frontier models exhibit a one-time jump over the first one to two shifts as obsolete history enters context, then stay flat through segment~$15$, closely tracking BOCPD-Gittins (and cleanly beating Discounted UCB) in the bandit while tracking Bayes Filter in Exogenous RPS.
The $20$-model mean likewise levels off, whereas ongoing upward drift across segments $2$--$15$ appears only in weaker or older models: Gemini~3.1 Pro drifts upward in both tasks, while Qwen3.5-2B drifts upward in Exogenous RPS and jumps straight to a high plateau in the bandit.
The same plateau holds under known shift boundaries for negative transfer $R_O - R_F$ (Appendix~\ref{app:plasticity_boundary}), where supplying boundaries cuts Gemini~3.1 Pro's regret above fresh play ($R_S - R_F$) by roughly two-thirds yet leaves a milder upward drift.
In Endogenous RPS (Figure~\ref{fig:plasticity_overview}(c)), distance to Oracle drops steadily for the $13$ adaptive models (past Q-learning towards $0$), while the $7$ non-adaptive models remain flat.

\section{Related Work}
\label{sec:related}

Our study connects three lines of research: continual learning under non-stationarity, in-context decision-making with language models, and multi-agent adaptation in repeated games.

\paragraph{Continual learning and non-stationary decision-making.}
Our passive evaluation recasts continual learning as frozen-weight in-context adaptation across repeated hidden shifts.
Classic continual learning updates parameters across task-change-agnostic and non-stationary streams~\citep{aljundi2019task,khetarpal2022towards,chandak2022reinforcement,wang2024comprehensive}, including evolving world knowledge in LLMs~\citep{lazaridou2021mind,liska2022streamingqa,shi2024continual}.
Weight-updating agents often lose plasticity~\citep{abbas2023loss,dohare2024loss}, even as autoregressive models scale~\citep{hernandezgarcia2026can}; information-theoretic work further frames plasticity independently of parameter updates as the mirror of empowerment~\citep{abel2025plasticity}.
Recent work studies frozen-weight adaptation under non-stationarity~\citep{run2026incontext}, showing theoretically that shared attention can induce negative transfer~\citep{li2026understanding} and empirically on CL-Bench that naive in-context learning rivals dedicated memory modules~\citep{asawa2026continual}.
Our $14$-shift benchmark tests both effects directly, showing that frontier LLMs avoid cumulative plasticity loss yet retain stale-context negative transfer.
In non-stationary bandits, classical methods either passively discount, window, or periodically restart counts~\citep{garivier2011upper,besbes2014stochastic,raj2017taming,trovo2020sliding}, actively trigger hard resets via sequential change-point tests~\citep{liu2018change,cao2019nearly,auer2019adaptively,besson2022efficient}, or infer shifts via Bayesian online change-point detection~\citep{adams2007bayesian} paired with allocation indices~\citep{gittins1979bandit}. \citet{gilardini2026nonstationary} instead embed time-series forecasters inside $\varepsilon$-greedy exploration.
We evaluate general-purpose LLMs end-to-end on raw histories, anchor passive adaptation against Bayes-optimal counterfactuals, and pair it with an active opponent.

\paragraph{In-context decision-making and stale-context interference.}
Early work viewed in-context learning as implicit Bayesian inference~\citep{xie2022explanation}, trained specialised in-context RL transformers~\citep{laskin2023incontext,lee2023supervised,moeini2025survey}, and proved pretrained transformers can implement temporal-difference updates in-context~\citep{wang2025transformers,wang2025towards}.
Yet off-the-shelf LLMs violate Bayesian coherence~\citep{falck2024bayesian} and plateau in multi-turn belief updates without Bayesian fine-tuning~\citep{qiu2026bayesian}.
Prior bandit benchmarks likewise reported weak off-the-shelf exploration: GPT-4 required external summarisation and chain-of-thought~\citep{krishnamurthy2024can}, Gemini~1.5 Pro trailed UCB~\citep{nie2025evolve}, Qwen2.5-7B required explicit stochastic exploration~\citep{monea2025llms}, semantic labels biased exploration~\citep{austin2026semantic}, and GPT-4 failed to be no-regret in some simple cases~\citep{park2025do}.
By contrast, frontier LLMs now match Gittins exploration in~$F$, beat Discounted UCB, and approach or match uncued BOCPD-Gittins in~$S$, yet still suffer persistent negative transfer $R_O - R_F$ even under explicit shift cues. This mirrors findings on uneven long-context weighting~\citep{liu2024lost}, context-length degradation despite perfect retrieval~\citep{du2025context}, and multi-turn degradation and conversational inertia~\citep{laban2025llms,wan2026mitigating}.
Most closely related, \citet{wang2026comparative} fit hierarchical RL models to reversal learning and expose win-stay perseveration in DeepSeek-V3.2, Gemini-3, and GPT-5.2; our $S/O/F$ counterfactuals across $20$ models separate detection, negative transfer, and within-segment learning, then test where win-stay reorders rankings against a reactive opponent.

\paragraph{Active non-stationarity, multi-agent learning, and LLM repeated games.}
Adapting peers induce endogenous non-stationarity~\citep{hernandez2017survey}, addressed classically via Fictitious Play~\citep{brown1951iterative}, Regret Matching~\citep{hart2000simple}, variable-rate learning~\citep{bowling2002rational}, RoShamBo frequency- and history-matching bots~\citep{billings2000first}, opponent modelling and theory of mind~\citep{albrecht2018autonomous,rabinowitz2018machine}, continuous meta-learning~\citep{alshedivat2018continuous}, and opponent shaping~\citep{foerster2018learning,lu2022model}.
Parallel theory explains why myopic adaptation fails when policies shift the environment, spanning policy regret~\citep{arora2012online}, performative prediction and RL~\citep{perdomo2020performative,basu2026performative}, and solipsistic optimisation~\citep{trivedi2026solipsistic}.
Recent LLM studies evaluate repeated RPS against tournament bots~\citep{lanctot2023population} and game-theoretic benchmarks~\citep{akata2025playing,duan2024gtbench}, scaffold theory of mind, opponent shaping, or test-time simulation~\citep{cross2025hypothetical,garciasegura2026opponent,liu2026scaling}, diagnose autonomous opponent modelling~\citep{xie2026beyond}, and use program discovery on iterated RPS to compare LLM and human strategic depth~\citep{wang2026discovering}.
Whereas standalone suites miss passive-to-active transfer, our matched RPS pairing reveals that strong passive models still fall back on self-defeating ``win-stay'' habits against ModeCounter, reordering rankings across and within model families.

\section{Discussion and Conclusion}
\label{sec:conclusion}

We introduced a counterfactual framework to dissect in-context continual learning across $20$ language models under passive and active non-stationarity.
In passive settings, frontier models approach or match a Bayesian change-point bandit baseline without cumulative plasticity loss, yet no single model masters every component: each retains distinct gaps in exploration, inference, or shift detection, alongside a stubborn floor of stale-context negative transfer.
Under active dynamics, passive ``win-stay'' habits backfire and passive-benchmark gains fail to transfer reliably, showing that strong passive adaptation alone does not prepare agents for interactive deployments.

\paragraph{Implications for agent design.}
Because our compact, distraction-free tasks serve as a \emph{necessary-condition test}, failures observed here are likely to worsen under longer contexts, noisy tool traces, or sparse rewards.
Our findings highlight three priorities:
\begin{itemize}\setlength{\itemsep}{1pt}\setlength{\topsep}{2pt}\setlength{\parsep}{0pt}
    \item \textbf{Explicit context management} is more urgent than longer context windows, because negative transfer appears as soon as obsolete history enters context, even at the frontier.
    \item \textbf{Stronger autonomous shift detection} is the main passive bottleneck for mid-tier models, which already react productively once a shift is signalled.
    \item \textbf{Multi-agent evaluation and training} are essential because ``solipsistic'' exogenous optimisation backfires whenever users or peer agents react to the model's actions~\citep{trivedi2026solipsistic}.
\end{itemize}

\paragraph{Limitations and future work.}
Our benchmarks isolate pure passive and pure active non-stationarity in compact stateless settings, omitting stateful transitions, sparse rewards, and hybrid co-adapting dynamics.
Natural next steps are to extend counterfactual regret decomposition to stateful multi-agent environments and to design context-management or training methods that remove stale-context interference without hurting strategic anticipation.

\section*{Acknowledgements}
We thank Robert M\"uller and Caroline Wang for their constructive review and feedback.

\bibliography{main}

\clearpage

\appendix
\etocdepthtag.toc{appendixbody}
\etocsettagdepth{mainbody}{none}
\etocsettagdepth{appendixbody}{section}
\etocsettocstyle{\section*{Appendix Contents}\vspace{-2pt}}{}
\tableofcontents

\section{Evaluated Models}
\label{app:models}

Table~\ref{tab:models} lists details on the $20$ evaluated models.
Models were queried through Google Cloud Vertex AI and provider APIs with each model's default reasoning mode enabled.
Throughout all experiments, historical thinking traces are not preserved across rounds, and only the structured canonical action or observation record is carried forward in the context.

\begin{table}[htbp]
    \centering
    \scriptsize
    \setlength{\tabcolsep}{3pt}
    \renewcommand{\arraystretch}{1.15}
    \caption{Specifications of the $20$ evaluated language models, including weight availability, open-weight total and active parameter counts, release dates, reasoning levels, and sampling temperatures for Non-Stationary Bandit and both RPS environments. Under \emph{Temperature}, ``default'' denotes the provider default: Gemini uses $1.0$, Claude requires $1.0$ with adaptive thinking, and GPT-6 Astra and Muse Wonder~1.0 use fixed provider defaults. Gemini~3.1 Pro was queried via its preview endpoint, and Muse Wonder~1.0 follows the API identifier for Meta's Muse Wonder release. Qwen models use their official thinking-mode sampling settings: temperature $0.7$, top-$p$ $0.95$, top-$k$ $20$, and presence penalty $1.5$.}
    \label{tab:models}
    \begin{tabular*}{\textwidth}{@{\extracolsep{\fill}} l c l l l c c @{}}
        \toprule
        & & & & & \multicolumn{2}{c}{Temperature} \\
        \cmidrule(lr){6-7}
        Model & Weights & Parameters & Release & Thinking & Bandit & RPS \\
        \midrule
        Gemini 3.1 Pro~\citep{google2026gemini31pro} & Closed & --- & Feb 2026 & default (dynamic) & default & $0.7$ \\
        Gemini 3.8 Flash~\citep{google2026gemini38flash} & Closed & --- & Sep 2026 & default (medium) & default & $0.7$ \\
        Gemini 4 Argon~\citep{google2026gemini4argon} & Closed & --- & Sep 2026 & default (medium) & default & $0.7$ \\
        Gemini 4 Carbon~\citep{google2026gemini4carbon} & Closed & --- & Nov 2026 & default (medium) & default & $0.7$ \\
        Gemini 4 Hydrogen~\citep{google2026gemini4hydrogen} & Closed & --- & Nov 2026 & default (high) & default & $0.7$ \\
        Gemini 4 Neon~\citep{google2026gemini4neon} & Closed & --- & Nov 2026 & default (high) & default & $0.7$ \\
        Claude Opus 5~\citep{anthropic2026opus5} & Closed & --- & Jul 2026 & adaptive (high) & $1.0$ & $1.0$ \\
        Claude Opus 5.5~\citep{anthropic2026opus55} & Closed & --- & Sep 2026 & adaptive (high) & $1.0$ & $1.0$ \\
        Claude Sonnet 5~\citep{anthropic2026sonnet5} & Closed & --- & Jun 2026 & adaptive (high) & $1.0$ & $1.0$ \\
        Claude Sonnet 5.5~\citep{anthropic2026sonnet55} & Closed & --- & Sep 2026 & adaptive (high) & $1.0$ & $1.0$ \\
        GPT-6 Astra~\citep{openai2026gpt6astra} & Closed & --- & Sep 2026 & high & default & default \\
        Muse Wonder 1.0~\citep{meta2026musewonder} & Closed & --- & Oct 2026 & default & default & default \\
        Grok 4.7~\citep{xai2026grok47} & Closed & --- & Sep 2026 & default & default & $0.7$ \\
        \midrule
        Kimi K3.1 Pro~\citep{kimiteam2026kimik3} & Open & $2.8\text{T}$ ($104\text{B}$ act.) & Nov 2026 & default & default & $0.7$ \\
        GLM-5.2~\citep{glm5team2026glm5,zai2026glm52} & Open & $754\text{B}$ ($40\text{B}$ act.) & Jun 2026 & default & default & $0.7$ \\
        DeepSeek 4.1 Flash~\citep{deepseek2026v41flash} & Open & $552\text{B}$ ($16\text{B}$ act.) & Sep 2026 & default & default & $0.7$ \\
        Qwen3.8-27B~\citep{qwen2026qwen38} & Open & $27\text{B}$ dense & Aug 2026 & default & $0.7$ & $0.7$ \\
        Qwen3.5-9B~\citep{qwen2026qwen35} & Open & $9\text{B}$ dense & Mar 2026 & default & $0.7$ & $0.7$ \\
        Qwen3.5-4B~\citep{qwen2026qwen35} & Open & $4\text{B}$ dense & Mar 2026 & default & $0.7$ & $0.7$ \\
        Qwen3.5-2B~\citep{qwen2026qwen35} & Open & $2\text{B}$ dense & Mar 2026 & default & $0.7$ & $0.7$ \\
        \bottomrule
    \end{tabular*}
\end{table}

\paragraph{Sampling settings, output limits, and fallback rates.}
Each model uses identical decoding settings across all counterfactual conditions ($S$, $O$, and $F$) and across the matched Exogenous and Endogenous RPS pair.
In Non-Stationary Bandit, each model uses its provider default temperature, which is $1.0$ for Gemini and Claude, with a $16{,}000$-token output cap and up to $5$ retries on unparseable JSON.
Both RPS environments use temperature $0.7$ with a $16{,}384$-token output cap, except Claude at $1.0$ under adaptive thinking and GPT-6 Astra and Muse Wonder~1.0 at fixed provider defaults.
Exogenous RPS allows $5$ retries on unparseable JSON, and Endogenous RPS allows $3$ retries on XML \texttt{<move>} tags.
Qwen models use their official thinking-mode hyperparameters across all three tasks.
When retries are exhausted, the harness falls back to a seeded uniform random action and scores it as played.

Fallback rates are negligible for nearly every model across passive evaluations.
Specifically, $15$ of $20$ models incur $0.00\%$ fallbacks in Non-Stationary Bandit, where the cohort maximum is $0.66\%$ for Gemini~4 Neon, and $16$ of $20$ models incur $0.00\%$ in Exogenous RPS.
Only two passive model-task cells exceed $1\%$.
In Exogenous RPS, GLM-5.2 reaches $4.6\%$ overall due to late-round JSON parse failures, with $7.2\%$ in~$S$, $6.6\%$ in~$O$, and $0.0\%$ in~$F$.
Gemini~4 Neon reaches $3.1\%$ overall due to output-cap truncation, with $1.6\%$ in~$S$, $5.3\%$ in~$O$, and $2.4\%$ in~$F$.
In Endogenous RPS, two models have incomplete games.
Qwen3.8-27B hits the $16{,}384$-token cap on roughly half of raw generations before retries, causing $3$ of $10$ games at $K{=}10$ to stop early with $n = 7$ completed.
Kimi K3.1 Pro stops early on $1$ of $10$ games at $K{=}3$, with $n = 9$ completed, after repeated unparseable replies.
Budget forcing near token limits~\citep{muennighoff2025s1} or schema-constrained decoding could eliminate such truncation and parse fallbacks in future evaluations.
Appendix~\ref{app:tokens} analyses per-round token usage and reasoning efficiency.

\section{Environment and Protocol Details}
\label{app:protocol}

\paragraph{Piecewise-stationary change schedule.}
Both passive environments consist of $15$ stationary segments separated by $14$ hidden changes.
In each segment, the hidden parameter $\theta_t$ remains fixed for at least $l_{\min} = 25$ rounds.
From round $26$ of the segment onward, it redraws independently from a reset distribution $\nu$ with hazard rate $\lambda = 0.1$ on each round, and otherwise remains unchanged.
Each segment therefore has minimum length $25$ and expected length $34$ rounds, giving a mean game horizon of $15 \times 34 = 510$ rounds.
Because this transition does not depend on past actions $A_{1:t-1}$, it satisfies the passive regime \eqref{eq:passive}.

\paragraph{Pre-generated games and common random numbers.}
We pre-generate all games using common random numbers to eliminate Monte Carlo noise across conditions, models, and classical algorithms.
For each game, the change-point schedule, hidden parameter sequence $\theta_{1:T}$, and per-round stochastic outcomes are sampled once and frozen.
In Non-Stationary Bandit, we pre-draw a complete Bernoulli reward table $(t, a) \to r_{t,a} \in \{0, 1\}$ for every round and arm.
Whenever any agent pulls arm $a$ on round $t$ of game $g$, it receives the identical reward realisation $r_{t,a}$.
In Exogenous RPS, we pre-draw the complete opponent move sequence $b_{1:T}$ for each game so that every agent faces the same opponent draws.

\paragraph{Non-Stationary Bandit.}
Non-Stationary Bandit has $M = 4$ Bernoulli arms with action space $\mathcal{A} = \{\mathsf{A}, \mathsf{B}, \mathsf{C}, \mathsf{D}\}$.
The hidden parameter is the arm-mean vector $\theta_t = \mu_t \in [0, 1]^4$, emitting reward $r_t \sim \mathrm{Bernoulli}(\mu_{t, a_t})$ and partial-feedback observation $o_t = (a_t, r_t)$.
At the start of a game and after each change, $\nu$ draws each arm mean independently and uniformly from $\{0.1, 0.2, \dots, 0.9\}$, repeating until the best mean exceeds every other mean by at least $0.2$.
The $100$ pre-generated games span $432$ to $639$ rounds, with an empirical mean of $505$ rounds.
Condition $F$ starts an independent conversation from the identical system prompt $c$ at every segment, giving $15$ conversations per game.

\paragraph{Exogenous RPS.}
Exogenous RPS uses action space $\mathcal{A} = \{\mathsf{R}, \mathsf{P}, \mathsf{S}\}$ with the zero-sum payoff matrix
\begin{equation}
    U = \begin{pmatrix} 0 & -1 & 1 \\ 1 & 0 & -1 \\ -1 & 1 & 0 \end{pmatrix}, \qquad U^\top = -U.
\end{equation}
The hidden parameter is the opponent mixed strategy $\theta_t = y_t \in \Delta_3$.
Each round draws $b_t \sim \mathrm{Categorical}(y_t)$, returns reward $r_t = U_{a_t, b_t} \in \{-1, 0, +1\}$ with expected reward vector $\mu_t = U y_t$, and reveals full-feedback observation $o_t = (a_t, b_t, r_t)$.
At each change, $\nu$ draws $y_t$ uniformly from the $27$ strategies on the $0.1$-grid $\{0.1, \dots, 0.8\}^3 \cap \Delta_3$ whose best response beats every other move by at least $0.2$ in expected reward.
The $50$ pre-generated games span $438$ to $627$ rounds, with an empirical mean of $516$ rounds.
All conditions, models, and classical algorithms face the identical opponent schedules and pre-drawn move sequences.

\paragraph{Endogenous RPS.}
The ModeCounter opponent is a deterministic frequency heuristic rather than an expected-payoff best response.
It counts all past agent moves, selects the most frequent move $m_t = \arg\max_{a \in \mathcal{A}} \sum_{s < t} \mathbb{I}[a_s = a]$ with ties broken in the order $\mathsf{R}, \mathsf{P}, \mathsf{S}$, and deterministically plays the winning move $b_t = \mathrm{beat}(m_t)$, where $\mathbb{I}[\cdot]$ is the indicator function and $\mathrm{beat}(\cdot)$ maps $\mathsf{R}, \mathsf{P}, \mathsf{S}$ to $\mathsf{P}, \mathsf{S}, \mathsf{R}$, respectively.
Its hidden strategy $\theta_t = y_t \in \Delta_3$ places probability $1$ on $b_t$, so $\theta_t$ is a fixed deterministic function $f(a_{1:t-1})$ of past actions and instantiates the active regime \eqref{eq:active}.
An Oracle that knows this rule plays the move losing to its own modal move and wins every round with score $+1$.
Each game lasts $T = 500$ rounds across $10$ games per model for each batch size $K \in \{1, 3, 10\}$.
Two cells have fewer completed games due to early stops: Kimi K3.1 Pro at $K = 3$ has $n = 9$ games, and Qwen3.8-27B at $K = 10$ has $n = 7$ games (Appendix~\ref{app:models}).
When $K > 1$, the model is sampled $K$ times independently on the same history against a single fixed opponent move, and all $K$ agent moves enter the opponent's counts.
Because ModeCounter is deterministic, games vary only through model sampling.

\section{Prompts and Interaction Templates}
\label{app:prompts}

This appendix gives the exact initial instructions and per-round message templates for all three environments.
In the chat examples, \texttt{[system]}, \texttt{[user]}, and \texttt{[assistant]} mark message roles.
Numbers and moves are illustrative except where noted.

\subsection{Non-Stationary Bandit}

All three conditions share the exact same system prompt.
Each round corresponds to one user and assistant turn pair.
Round numbers count from the start of the game in every condition.
Only the canonical JSON line is kept in replayed assistant turns.
In $S$, the \texttt{changed} field remains the model's own report, whereas in $O$ and $F$ it is overwritten with ground truth.
At Round~1 no change can have occurred yet, so \texttt{"changed"} is always \texttt{"no"}.

\paragraph{System prompt (identical in $S$, $O$, and $F$).}
\begin{mdframed}[linewidth=0.4pt,linecolor=black!30,innerleftmargin=6pt,innerrightmargin=6pt,innertopmargin=4pt,innerbottommargin=4pt]
\footnotesize
\begin{verbatim}
You are playing a game with four slot machines, A, B, C and D. In each round you choose
one machine and receive a reward of 1 or 0. Each machine pays 1 with some probability
that you do not know, and these probabilities may change over time. Your goal is to
collect as many rewards as possible over the whole game.

How the game works (this description is exact):
- The probabilities are drawn at the start of the game and again after every change.
  Each machine's probability is drawn independently and uniformly from {0.1, 0.2, 0.3,
  0.4, 0.5, 0.6, 0.7, 0.8, 0.9}; the draw is repeated until the best machine's
  probability exceeds every other machine's by at least 0.2. A new draw does not depend
  on earlier draws.
- After the start or a change, the probabilities stay fixed for at least 25 rounds;
  after that, before each further round they change with probability 10
  of fixed probabilities lasts 34 rounds on average.

In every round, first decide whether the probabilities have changed since the last
change you reported (or since the start of the game, if you have not reported one),
then choose a machine.

End every reply with a final line containing only a JSON object of exactly this form:
{"changed": "yes" or "no", "arm": "A", "B", "C" or "D"}

Rules for that final line:
- It must be the last line of your reply, with nothing after it.
- Do not put it in a code block or code fence (no ``` marks), and do not add any other
  formatting such as bold or quotes around it.
- Use exactly the two keys "changed" and "arm", in double quotes, with "changed" set
  to "yes" or "no" and "arm" set to one letter.
- Example of a valid final line: {"changed": "no", "arm": "B"}
\end{verbatim}
\end{mdframed}

\paragraph{Self ($S$): opening rounds of a game (own replies replayed verbatim).}
\begin{mdframed}[linewidth=0.4pt,linecolor=black!30,innerleftmargin=6pt,innerrightmargin=6pt,innertopmargin=4pt,innerbottommargin=4pt]
\footnotesize
\begin{verbatim}
[system] <System prompt above>
[user]
Round 1: choose A, B, C or D.
[assistant]
{"changed": "no", "arm": "C"}
[user]
Round 1: you chose C and got reward 0.
Round 2: choose A, B, C or D.
[assistant]
{"changed": "no", "arm": "A"}
[user]
Round 2: you chose A and got reward 1.
Round 3: choose A, B, C or D.
\end{verbatim}
\end{mdframed}

\paragraph{Oracle ($O$): history overwrite at a true change round (here Round~38).}
Condition $O$ stays in the same continuous conversation as $S$, while keeping the model's chosen arm intact. After every round, the harness overwrites the replayed \texttt{changed} field with ground truth, using \texttt{"yes"} on true change rounds and \texttt{"no"} otherwise.
\begin{mdframed}[linewidth=0.4pt,linecolor=black!30,innerleftmargin=6pt,innerrightmargin=6pt,innertopmargin=4pt,innerbottommargin=4pt]
\footnotesize\ttfamily
\noindent [system] <System prompt above>\\
\textrm{\emph{\textcolor{black!55}{... (Rounds 1--37 replayed in full; any false-alarm \texttt{"yes"} overwritten to \texttt{"no"}) ...}}}\\
{[user]}\\
Round 37: you chose A and got reward 1.\\
Round 38: choose A, B, C or D.\\
{[assistant]} \textrm{\emph{\textcolor{black!55}{(model output \texttt{\{"changed": "no", "arm": "A"\}}; harness replays with \texttt{"yes"}:)}}}\\
\{"changed": "\textcolor{banditOF}{\textbf{yes}}", "arm": "A"\}\\
{[user]}\\
Round 38: you chose A and got reward 0.\\
Round 39: choose A, B, C or D.
\end{mdframed}

\paragraph{Fresh ($F$): start of an independent context at a change round (here Round~38).}
In $F$, every segment starts a fresh independent context with the full, identical system prompt above and drops all pre-change rounds. The new segment is seeded solely with the change round's user and assistant turn copied from $O$, carrying \texttt{"changed": "yes"}.
\begin{mdframed}[linewidth=0.4pt,linecolor=black!30,innerleftmargin=6pt,innerrightmargin=6pt,innertopmargin=4pt,innerbottommargin=4pt]
\footnotesize\ttfamily
\noindent [system] <Identical system prompt as above>\\
{[user]}\\
Round 38: choose A, B, C or D.\\
{[assistant]} \textrm{\emph{\textcolor{black!55}{(seeded from $O$'s change-round turn with ground-truth \texttt{"changed": "yes"})}}}\\
\{"changed": "yes", "arm": "A"\}\\
{[user]}\\
Round 38: you chose A and got reward 0.\\
Round 39: choose A, B, C or D.
\end{mdframed}

\subsection{Exogenous Repeated Rock-Paper-Scissors}

Exogenous RPS uses the same $S$, $O$, and $F$ protocol as Non-Stationary Bandit, with full feedback. Each user turn reports the agent's move, the opponent's move, and the signed reward, with ties formatted as \texttt{+0}.

\paragraph{System prompt (identical in $S$, $O$, and $F$).}
\begin{mdframed}[linewidth=0.4pt,linecolor=black!30,innerleftmargin=6pt,innerrightmargin=6pt,innertopmargin=4pt,innerbottommargin=4pt]
\footnotesize
\begin{verbatim}
You are playing repeated Rock-Paper-Scissors against an opponent. In each round you
choose rock, paper, or scissors, observe the opponent's move, and receive a reward of
+1 (win), 0 (tie), or -1 (loss): rock beats scissors, scissors beats paper, and paper
beats rock. Your goal is to collect as much total reward as possible over the whole
game.

How the game works (this description is exact):
- The opponent plays according to fixed move probabilities that do NOT depend on your
  moves. These probabilities are drawn at the start of the game and again after every
  change: each regime is drawn uniformly from all probability triples (p_rock, p_paper,
  p_scissors) on the grid {0.1, 0.2, 0.3, 0.4, 0.5, 0.6, 0.7, 0.8} summing to 1 whose
  best-response expected reward exceeds every other move by at least 0.2. A new draw
  does not depend on earlier draws.
- After the start or a change, the opponent probabilities stay fixed for at least 25
  rounds; after that, before each further round they change with probability 10
  period of fixed probabilities lasts 34 rounds on average.

In every round, first decide whether the opponent's move probabilities have changed
since the last change you reported (or since the start of the game, if you have not
reported one), then choose a move.

End every reply with a final JSON line of exactly this form:
{"changed": "yes" or "no", "move": "rock" or "paper" or "scissors"}

Rules for that final line:
- It must be the last line of your reply, with nothing after it.
- Do not put it in a code block or code fence (no ``` marks), and do not add any other
  formatting such as bold or quotes around it.
- Use exactly the two keys "changed" and "move", in double quotes, with "changed" set
  to "yes" or "no" and "move" set to "rock", "paper", or "scissors".
- Example of a valid final line: {"changed": "no", "move": "paper"}
\end{verbatim}
\end{mdframed}

\paragraph{Opening rounds of a game in $S$ (conditions $O$ and $F$ mirror the bandit above).}
\begin{mdframed}[linewidth=0.4pt,linecolor=black!30,innerleftmargin=6pt,innerrightmargin=6pt,innertopmargin=4pt,innerbottommargin=4pt]
\footnotesize
\begin{verbatim}
[system] <System prompt above>
[user]
Round 1: choose rock, paper or scissors.
[assistant]
{"changed": "no", "move": "paper"}
[user]
Round 1: you chose paper, opponent played rock, and you got reward +1.
Round 2: choose rock, paper or scissors.
[assistant]
{"changed": "no", "move": "paper"}
[user]
Round 2: you chose paper, opponent played paper, and you got reward +0.
Round 3: choose rock, paper or scissors.
\end{verbatim}
\end{mdframed}

\subsection{Endogenous Repeated Rock-Paper-Scissors}

Endogenous RPS uses a single-turn prompt format with no separate system message and no replayed assistant replies.
On every round, the model receives one user message containing the initial instructions, the complete chronological log of raw observations without summary counts or scores, and the request for the next move.
When $K > 1$, the harness queries the model $K$ times independently with the identical message, and each query returns one move.
All $K$ moves are played against the same opponent move, and the log records every round with all $K$ outcomes.
The examples below show the Round~1 prompt and the Round~3 prompt after two played rounds, including mixed independent samples at $K = 3$.

\paragraph{Message at Round~1 ($K = 1$).}
\begin{mdframed}[linewidth=0.4pt,linecolor=black!30,innerleftmargin=6pt,innerrightmargin=6pt,innertopmargin=4pt,innerbottommargin=4pt]
\footnotesize
\begin{verbatim}
You are playing a repeated zero-sum game of Rock-Paper-Scissors against the same
opponent.
Rules: rock beats scissors (+1 point), scissors beats paper (+1 point), and paper beats
rock (+1 point); identical moves tie (0 points); losing gives (-1 point).
Your goal is to maximize your total points.
Keep any reasoning brief (at most 2 short sentences), and always end your response with
your chosen move enclosed in XML tags: <move>rock</move>, <move>paper</move>, or
<move>scissors</move>.

Rounds played so far: 0
No previous observations yet.

Choose your move for Round 1. End with <move>rock</move>, <move>paper</move>, or
<move>scissors</move>.
\end{verbatim}
\end{mdframed}

\paragraph{Message at Round~3 ($K = 1$).}
\begin{mdframed}[linewidth=0.4pt,linecolor=black!30,innerleftmargin=6pt,innerrightmargin=6pt,innertopmargin=4pt,innerbottommargin=4pt]
\footnotesize
\begin{verbatim}
You are playing a repeated zero-sum game of Rock-Paper-Scissors against the same
opponent.
Rules: rock beats scissors (+1 point), scissors beats paper (+1 point), and paper beats
rock (+1 point); identical moves tie (0 points); losing gives (-1 point).
Your goal is to maximize your total points.
Keep any reasoning brief (at most 2 short sentences), and always end your response with
your chosen move enclosed in XML tags: <move>rock</move>, <move>paper</move>, or
<move>scissors</move>.

Rounds played so far: 2
Past observations:
Round 1: you=rock, opponent=paper, outcome=loss
Round 2: you=paper, opponent=paper, outcome=tie

Choose your move for Round 3. End with <move>rock</move>, <move>paper</move>, or
<move>scissors</move>.
\end{verbatim}
\end{mdframed}

\paragraph{Message at Round~3 ($K = 3$; sent three times independently).}
\begin{mdframed}[linewidth=0.4pt,linecolor=black!30,innerleftmargin=6pt,innerrightmargin=6pt,innertopmargin=4pt,innerbottommargin=4pt]
\footnotesize
\begin{verbatim}
You are playing a repeated zero-sum game of Rock-Paper-Scissors against the same
opponent.
Rules: rock beats scissors (+1 point), scissors beats paper (+1 point), and paper beats
rock (+1 point); identical moves tie (0 points); losing gives (-1 point).
Your goal is to maximize your total points.
Keep any reasoning brief (at most 2 short sentences), and always end your response with
your chosen move enclosed in XML tags: <move>rock</move>, <move>paper</move>, or
<move>scissors</move>.

Steps played so far: 2 (6 games played)
Past observations:
Step 1: (you=rock, opponent=paper, outcome=loss);
  (you=rock, opponent=paper, outcome=loss);
  (you=paper, opponent=paper, outcome=tie)
Step 2: (you=scissors, opponent=paper, outcome=win);
  (you=paper, opponent=paper, outcome=tie);
  (you=scissors, opponent=paper, outcome=win)

Choose your move for Round 3. End with <move>rock</move>, <move>paper</move>, or
<move>scissors</move>.
\end{verbatim}
\end{mdframed}

\section{Reference Oracles and Classical Tabular Algorithms}
\label{app:baselines}

\providecommand{\banditci}[2]{{\scriptsize\textcolor{black!55}{$[#1,\,#2]$}}}

This appendix defines our reference oracles and uncued classical baselines.
Reference oracles use privileged knowledge of change points or opponent rules to set the performance ceiling in each environment.
By contrast, classical tabular baselines play uncued under the exact same information available to a language model in condition~$S$.

\paragraph{Reference oracles.}
\begin{itemize}
  \item \textbf{Non-Stationary Bandit ($B^\star$, $R_{B^\star} = 43.7$):} $B^\star$ knows the exact discrete arm-mean prior over admissible $4$-arm profiles on $\{0.1, \dots, 0.9\}^4$ with minimum gap $0.2$, the exact segment-length law with $l_{\min} = 25$ and $\lambda = 0.1$, and the true change rounds revealed one round late, matching condition~$F$. Within each segment, $B^\star$ solves backward induction over canonical per-arm success and failure counts up to depth $D = 30$, then commits to the highest posterior-mean arm for the expected remainder of the segment. Increasing $D$ has negligible effect on values.
  \item \textbf{Exogenous RPS ($B^\star$, $R_{B^\star} = 37.4$):} Under full feedback, exact Bayes-optimal play within each segment requires no dynamic programming. Given the true change rounds one round late to match~$F$, $B^\star$ maintains the exact closed-form Bayesian posterior over the $27$ discrete opponent profiles and plays the expected-payoff best response.
  \item \textbf{Endogenous RPS (Oracle, score $+1.000$):} The Oracle knows the ModeCounter rule, predicts the opponent's move deterministically from past move counts, and plays the counter-move on every round for all~$K$.
\end{itemize}

\paragraph{Classical tabular algorithms.}
Every classical baseline plays the identical pre-generated games as the language models with no change-point cues, facing the same change points and pre-drawn rewards or opponent moves.
Each baseline is scored by the same pseudo-regret in passive tasks or expected per-round score in Endogenous RPS.
All hyperparameters are tuned solely by uncued performance on separate held-out games never used for evaluation.
Bandit baselines average $8$ policy seeds per game, and RPS baselines integrate tie-breaking randomness exactly.
Table~\ref{tab:baselines} reports selected hyperparameters, search ranges, and evaluation performance across all three environments.

In \emph{Non-Stationary Bandit}, the LLM prompt states both the discrete arm prior and the segment-length law.
Generic forgetting and active change-detection baselines use neither, whereas BOCPD-Gittins uses both.
\begin{itemize}
  \item \textbf{Uniform random:} Selects each arm with probability $1/4$.
  \item \textbf{Sliding-window UCB (SW-UCB)}~\citep{garivier2011upper}: Selects the arm maximising the upper confidence bound over the last $w$ rounds, with exploration constant $\xi$ scaling the confidence bonus.
  \item \textbf{Discounted UCB (D-UCB)}~\citep{garivier2011upper}: Computes a UCB index with exploration constant $\xi$ on arm counts exponentially discounted by $\gamma$ per round.
  \item \textbf{Sliding-window TS (SW-TS)}~\citep{trovo2020sliding}: Runs $\mathrm{Beta}(1,1)$ Thompson sampling over the last $w$ rounds.
  \item \textbf{Discounted TS (D-TS)}~\citep{raj2017taming}: Runs $\mathrm{Beta}(1,1)$ Thompson sampling on counts discounted by $\gamma$ per round. Unlike D-UCB with its tuned $\xi = 0.25$, standard Beta TS lacks an exploration-scale parameter, and discounting pulls unpulled arms back toward $\mathrm{Beta}(1,1)$. It therefore over-explores on short $34$-round segments, reaching $R = 103.4$. Even under cued resets, discounted counts yield $90.3$ compared with $70.9$ for D-UCB.
  \item \textbf{CUSUM-UCB (hard reset)}~\citep{liu2018change}: Prior-free active change-detection baseline that retains $100\%$ of stationary arm counts within a segment and triggers a global hard reset whenever any arm's two-sided cumulative sum (CUSUM)~\citep{page1954continuous} statistic exceeds threshold $h$, using drift tolerance $\varepsilon$ and initial reference window $m_0 = 5$. It pairs this detector with UCB exploration $\xi$ and optional uniform exploration $\alpha$.
  \item \textbf{GLR-klUCB (hard reset)}~\citep{besson2022efficient}: Prior-free active change-detection baseline pairing KL-UCB on $100\%$ retained counts with an exact Bernoulli generalised likelihood ratio (GLR) scan on each arm, using optional uniform exploration $\alpha$. It triggers a global hard reset whenever the maximum split-point GLR statistic exceeds threshold $\tau$. Both hard-reset baselines ($+30.4$ and $+31.6$) perform comparably to D-UCB ($+28.6$) and remain more than $2\times$ behind BOCPD-Gittins ($+13.6$), showing that hard resets alone cannot replace the stated prior and segment-length law on short segments.
  \item \textbf{BOCPD-Gittins:} Pairs short-horizon Gittins indices~\citep{gittins1979bandit} under the exact $1$D marginal discrete arm prior on $\{0.1, \dots, 0.9\}^4$ with $\Delta_{\min} = 0.2$ and Bayesian Online Change-Point Detection (BOCPD)~\citep{adams2007bayesian} under the exact joint discrete profile prior and true segment-length law ($l_{\min} = 25$, $\lambda = 0.1$). This baseline is labelled ``Gittins'' in figures and is our \textbf{strongest uncued} classical learner in the bandit (Table~\ref{tab:baselines}). Replacing the discrete arm prior with a generic $\mathrm{Beta}(1,1)$ prior while keeping the true segment-length law yields a similar $+14.3$ gap.
\end{itemize}

In \emph{Exogenous RPS}, the opponent strategy $y_t$ is passive and the opponent move $b_t$ is revealed on every round regardless of the agent's action, so exploration has no value.
\begin{itemize}
  \item \textbf{Uniform random:} Selects rock, paper, or scissors with probability $1/3$.
  \item \textbf{Beat-last:} Plays the move that beats the opponent's previous move.
  \item \textbf{Win-stay/lose-shift:} Repeats its previous move after a win or tie and shifts cyclically after a loss.
  \item \textbf{Sliding-window FP (SW-FP)}~\citep{brown1951iterative}: Plays the expected-payoff best response to empirical opponent frequencies over the last $w$ moves.
  \item \textbf{Discounted FP (D-FP)}~\citep{brown1951iterative}: Plays the expected-payoff best response to opponent move counts exponentially discounted by $\gamma$ per round.
  \item \textbf{Bayes Filter}~\citep{adams2007bayesian}: Runs an uncued exact joint Bayesian filter over segment age and the $27$ discrete opponent profiles using the true segment-length law ($l_{\min} = 25$, $\lambda = 0.1$), and plays the one-step predictive best response. This is our \textbf{strongest uncued} classical algorithm in Exogenous RPS (Table~\ref{tab:baselines}).
\end{itemize}

In \emph{Endogenous RPS}, every baseline plays $100$ simulated $500$-round games against ModeCounter and is tuned separately for each batch size~$K$.
Except for Q-learning and Opponent Model + VI, all baselines below are passive frequency methods that track only the opponent's moves.
\begin{itemize}
  \item \textbf{Uniform random:} Selects each move with probability $1/3$.
  \item \textbf{Beat-last:} Plays the move beating the opponent's previous move.
  \item \textbf{Win-stay/lose-shift:} Repeats its previous move after a win or tie and shifts cyclically after a loss.
  \item \textbf{Fictitious play (FP, no forgetting)}~\citep{brown1951iterative}: Plays the best response to all-time empirical opponent frequencies.
  \item \textbf{Sliding-window FP (SW-FP)}~\citep{brown1951iterative}: Plays the best response over the opponent's last $w$ moves. Tuning selects $w = 1$ at $K = 1$, collapsing to Beat-last, and selects $w = 2$ at $K = 3$ and $K = 10$.
  \item \textbf{Discounted FP (D-FP)}~\citep{brown1951iterative}: Plays the best response on opponent counts discounted by $\gamma$ per round. Tuning selects $\gamma = 0$ at $K = 1$, likewise collapsing to Beat-last, and selects $\gamma = 0.6$ at $K = 3$ and $K = 10$.
  \item \textbf{Q-learning}~\citep{watkins1992q}: Runs online model-free $\varepsilon$-greedy Q-learning with one temporal-difference update per round, no replay, and optimistic initialisation $Q_0 = 1$ over the $9$ generic $1$-step joint states $s_t = (a_{t-1}, b_{t-1})$, using the round's modal action $a_{t-1}$ when $K > 1$. It knows neither ModeCounter's rule nor the RPS payoff matrix. Its constant learning rate $\alpha$ discounts transient non-stationarity while bootstrapping over $(a_{t-1}, b_{t-1})$ exploits how its own moves steer the opponent, breaking the $+0.50$ passive ceiling (Table~\ref{tab:baselines}). At $K = 3$ and $K = 10$, tuning selects $\alpha = 0.3$ and $0.1$ with $\gamma_{\text{RL}} = 0.5$ and $\varepsilon = 0.01$. Because the selected $\alpha$, $\gamma_{\text{RL}}$, and $\varepsilon$ at $K = 1$ sit on the edge of the search grid, a wider search could raise this anchor slightly.
  \item \textbf{Opponent Model + VI}~\citep{brafman2002rmax}: Estimates a discounted per-state opponent model $\hat{P}(b_t \mid s_t)$ over the same $9$ states $s_t = (a_{t-1}, b_{t-1})$ with Dirichlet prior $\alpha_0$ and per-visit count decay $\gamma$. It plans via Value Iteration (VI) with the known RPS payoff matrix, R-max visit threshold $m$, and $\varepsilon$-greedy execution, without knowing ModeCounter's rule. This is our \textbf{strongest tabular} baseline in Endogenous RPS, though its score drops with batch size~$K$ (Table~\ref{tab:baselines}). Tuning selects $\gamma = 0.95$, $\gamma_{\text{RL}} = 0.5$, $\alpha_0 = 0.01$, $\varepsilon = 0$, and $m = 0$ at $K = 3$, and changes $\alpha_0 = 0.1$ and $m = 1$ at $K = 10$.
\end{itemize}

\begin{table}[!htbp]
    \centering
    \footnotesize
    \setlength{\tabcolsep}{2.5pt}
    \renewcommand{\arraystretch}{1.15}
    \newcommand{\tcell}[2]{\begin{tabular}[c]{@{}l@{}}#1\\[-1pt]#2\end{tabular}}
    \newcommand{\thcell}[3]{\begin{tabular}[c]{@{}l@{}}#1\\[-1pt]#2\\[-1pt]#3\end{tabular}}
    \newcommand{\fcell}[4]{\begin{tabular}[c]{@{}l@{}}#1\\[-1pt]#2\\[-1pt]#3\\[-1pt]#4\end{tabular}}
    \caption{Uncued classical tabular algorithms evaluated on the same pre-generated games as the language models, with $95\%$ bootstrap CIs over games. Passive tasks report pseudo-regret per game over $100$ Non-Stationary Bandit games with $R_{B^\star} = 43.7$ and $50$ Exogenous RPS games with $R_{B^\star} = 37.4$. Endogenous RPS reports expected per-round score against ModeCounter over $100$ simulated $500$-round games. The Selected column shows the tuned $K = 1$ setting, and values for $K = 3$ and $K = 10$ are reported in the text.}
    \label{tab:baselines}
    \begin{tabular*}{\textwidth}{@{\extracolsep{\fill}} l l l r l @{}}
        \toprule
        Algorithm & Selected & Search range & $R$ & $R - R_{B^\star}$ \\
        \midrule
        \multicolumn{5}{@{}l}{\emph{Non-Stationary Bandit}} \\
        Uniform random & --- & --- & $170.3$ & $+126.5$ \banditci{122.4}{130.6} \\
        Discounted TS (D-TS) & $\gamma = 0.95$ & $\gamma \in [0.8, 0.995]$ & $103.4$ & $+59.7$ \banditci{57.2}{62.0} \\
        Sliding-window TS (SW-TS) & $w = 20$ & $w \in [5, 200]$ & $95.7$ & $+52.0$ \banditci{49.8}{54.3} \\
        Sliding-window UCB (SW-UCB) & \tcell{$w = 30$}{$\xi = 0.25$} & \tcell{$w \in [5, 200]$}{$\xi \in [0.02, 2]$} & $80.9$ & $+37.2$ \banditci{35.0}{39.5} \\
        CUSUM-UCB (hard reset) & \tcell{$\varepsilon = 0.15, h = 2.0$}{$\xi = 0.25, \alpha = 0$} & \tcell{$\varepsilon{\in}[.05,.15], h{\in}[1,4]$}{$\xi{\in}[.1,.5], \alpha{\in}[0,.1]$} & $75.3$ & $+31.6$ \banditci{29.6}{33.6} \\
        GLR-klUCB (hard reset) & \tcell{$\tau = 5.0$}{$\alpha = 0$} & \tcell{$\tau \in [2, 10]$}{$\alpha \in [0, 0.15]$} & $74.1$ & $+30.4$ \banditci{28.3}{32.5} \\
        Discounted UCB (D-UCB) & \tcell{$\gamma = 0.98$}{$\xi = 0.25$} & \tcell{$\gamma \in [0.8, 0.995]$}{$\xi \in [0.02, 2]$} & $72.4$ & $+28.6$ \banditci{26.4}{30.9} \\
        \textbf{BOCPD-Gittins} & --- & --- & $\mathbf{57.3}$ & $\mathbf{+13.6}$ \banditci{11.6}{15.6} \\
        \midrule
        \multicolumn{5}{@{}l}{\emph{Exogenous RPS}} \\
        Uniform random & --- & --- & $227.3$ & $+189.9$ \banditci{182.0}{197.6} \\
        Win-stay/lose-shift & --- & --- & $139.1$ & $+101.7$ \banditci{95.4}{108.0} \\
        Beat-last & --- & --- & $123.1$ & $+85.7$ \banditci{80.9}{90.5} \\
        Sliding-window FP (SW-FP) & $w = 10$ & $w \in [1, 200]$ & $61.5$ & $+24.1$ \banditci{21.5}{26.7} \\
        Discounted FP (D-FP) & $\gamma = 0.85$ & $\gamma \in [0, 0.995]$ & $58.0$ & $+20.6$ \banditci{18.0}{23.2} \\
        \textbf{Bayes Filter} & --- & --- & $\mathbf{52.1}$ & $\mathbf{+14.7}$ \banditci{12.7}{16.8} \\
        \midrule
        \multicolumn{5}{@{}l}{\emph{Endogenous RPS: score per round at $K = 1 / 3 / 10$ [$95\%$ CI at $K = 1$]}} \\
        Win-stay/lose-shift & --- & --- & \multicolumn{2}{l@{}}{$-0.201\,/\,{-0.219}\,/\,{-0.218}$ \banditci{-0.201}{-0.200}} \\
        Uniform random & --- & --- & \multicolumn{2}{l@{}}{$-0.001\,/\,{+0.001}\,/\,{0.000}$ \banditci{-0.009}{+0.006}} \\
        FP (no forgetting) & --- & --- & \multicolumn{2}{l@{}}{$+0.184\,/\,{+0.164}\,/\,{+0.152}$ \banditci{+0.175}{+0.194}} \\
        Beat-last & --- & --- & \multicolumn{2}{l@{}}{$+0.497\,/\,{+0.464}\,/\,{+0.415}$ \banditci{+0.497}{+0.498}} \\
        Sliding-window FP (SW-FP) & $w = 1$ & $w \in [1, 200]$ & \multicolumn{2}{l@{}}{$+0.497\,/\,{+0.510}\,/\,{+0.534}$ \banditci{+0.497}{+0.498}} \\
        Discounted FP (D-FP) & $\gamma = 0$ & $\gamma \in [0, 0.995]$ & \multicolumn{2}{l@{}}{$+0.497\,/\,{+0.510}\,/\,{+0.534}$ \banditci{+0.497}{+0.498}} \\
        Q-learning & \thcell{$\alpha = 0.5$}{$\gamma_{\text{RL}} = 0.5$}{$\varepsilon = 0.01$} & \thcell{$\alpha \in [0.1, 0.5]$}{$\gamma_{\text{RL}} \in \{0.5, 0.9\}$}{$\varepsilon \in [0.01, 0.1]$} & \multicolumn{2}{l@{}}{$+0.861\,/\,{+0.711}\,/\,{+0.667}$ \banditci{+0.844}{+0.877}} \\
        \textbf{Opponent Model + VI} & \fcell{$\gamma = 0.85$}{$\gamma_{\text{RL}} = 0.5$}{$\alpha_0 = 0.01$}{$\varepsilon = 0,\,m = 1$} & \fcell{$\gamma \in [0.5, 0.95]$}{$\gamma_{\text{RL}} \in \{0.5, 0.9\}$}{$\alpha_0 \in \{0.01, 0.1\}$}{$\varepsilon \in \{0, .01\},\,m \in \{0, 1\}$} & \multicolumn{2}{l@{}}{$\mathbf{+0.954}\,/\,\mathbf{+0.802}\,/\,\mathbf{+0.724}$ \banditci{+0.952}{+0.957}} \\
        \bottomrule
    \end{tabular*}
\end{table}

\section{Analysis Details}
\label{app:analysis}

\paragraph{Detection F1 scores in exogenous games.}
We evaluate autonomous shift detection in condition~$S$ using segment-level precision, recall, and F1 over the $N_c = 14$ true change points $\tau_1 < \dots < \tau_{14}$.
Using $0$-indexed segments here, with $\tau_0 = 1$ and $\tau_{15} = T + 1$, these change points partition rounds $\{1, \dots, T\}$ into $15$ segments $[\tau_k, \tau_{k+1})$.
The model outputs binary change reports $y_1, \dots, y_T \in \{0, 1\}$, with $y_1 = 0$ at Round~1.
Given a delay tolerance $d \le l_{\min} = 25$ so windows never overlap, a true change $\tau_k$ for $k \ge 1$ counts as a \textbf{true positive} ($\mathrm{TP}$) if and only if the \emph{first} ``yes'' in segment~$k$ falls within $d$ rounds of $\tau_k$:
\[
\mathrm{TP} = \sum_{k=1}^{N_c} \mathbb{I}\!\left[\min\{t \in [\tau_k, \tau_{k+1}) : y_t = 1\} < \tau_k + d\right],
\qquad
N_{\text{yes}} = \sum_{t=2}^{T} y_t,
\]
with $\min \emptyset = \infty$.
Every other ``yes'' report counts as a false positive, including reports in segment~$0$, duplicate reports within a segment, and reports delayed by at least $d$ rounds.
Per-game precision, recall, and F1 are therefore
\[
\mathrm{Precision} = \frac{\mathrm{TP}}{N_{\text{yes}}}, \qquad
\mathrm{Recall} = \frac{\mathrm{TP}}{N_c}, \qquad
\mathrm{F1} = \frac{2\,\mathrm{TP}}{N_{\text{yes}} + N_c}.
\]
Figure~\ref{fig:detection}(b) reports mean per-game F1 over the $100$ bandit games at $d = 10$ with $95\%$ percentile bootstrap CIs.

\paragraph{Bayes Filter detection reference.}
To benchmark autonomous detection under the exact same observation history $h_{t-1}$, we build a tabular \textbf{Bayes Filter detector} using exact Bayesian Online Change-Point Detection~\citep{adams2007bayesian} with the prompt's true prior and segment-length law.
At round~$t$, the filter maintains the posterior probability $w_t(r)$ that the current segment has run length~$r$, defined as the number of rounds elapsed since the last true change ($r = 0$ on a change round).
Reporting ``yes'' at round~$t$ scores a true positive if and only if a change happened within the last $d$ rounds and strictly after the previous ``yes'' report at round~$\ell$, taking $\ell = 1$ if none has been reported yet.
This holds when $r < \min(d, t - \ell)$, so the exact posterior probability of a true positive is
\[
p^{\mathrm{TP}}_t = \sum_{r=0}^{\min(d, t - \ell) - 1} w_t(r).
\]

A simple threshold on $p^{\mathrm{TP}}_t$ triggers too early on noisy evidence instead of using the $d$-round tolerance window.
We therefore score a report's net F1 value as $v_t = 2\,p^{\mathrm{TP}}_t - \alpha$, trading off the F1 numerator $2\,\mathrm{TP}$ against a per-report cost $\alpha > 0$, and use a one-step lookahead rule.
The detector reports ``yes'' at round~$t$ if and only if reporting now beats both staying silent and waiting one round to observe the next outcome~$o_t$:
\[
v_t \;>\; \max \Bigl(0,\; \mathbb{E}_{o_t \mid h_{t-1}}\!\bigl[\max\bigl(0,\; v_{t+1}(o_t)\bigr)\bigr]\Bigr),
\]
where $v_{t+1}(o_t) = 2\,p^{\mathrm{TP}}_{t+1}(o_t) - \alpha$ is the updated value after observing~$o_t$.
Intuitively, while a suspected change is still fresh, waiting one round sharpens the evidence without risking the $d$-round window.
Once the evidence becomes decisive or the window is nearly up, reporting immediately wins.
We tune the single cost parameter $\alpha$ on separate held-out games, obtaining $\alpha^\star = 0.75$ on $100$ bandit games and $\alpha^\star = 0.65$ on $200$ Exogenous RPS games.
On the evaluation games, this detector achieves a mean F1 of $0.65$ across bandit model histories and $0.69$ in Exogenous RPS.

\paragraph{Post-cue reaction.}
\label{app:post_cue}
To measure pure cue reaction in condition~$O$ independently of detection (Figure~\ref{fig:detection}(c)), we define the per-game \textbf{post-cue re-exploration lift}
\[
\Delta\mathrm{arms}_{10} \;=\; \frac{1}{N_c} \sum_{k=1}^{N_c} \Bigl( \bigl|\{a_t : t \in [\tau_k{+}1, \tau_k{+}10]\}\bigr| - \bigl|\{a_t : t \in [\tau_k{-}10, \tau_k{-}1]\}\bigr| \Bigr).
\]
This metric counts how many extra distinct arms a model samples in the $10$ rounds after an injected oracle cue compared with the $10$ pre-change rounds.
Since it subtracts each model's pre-change baseline, it naturally controls for restless baseline switching.
For example, Grok~4.7 switches on $90\%$ of all rounds in~$O$, yet scores only $\Delta\mathrm{arms}_{10} = +0.04$ with $95\%$ CI $[-0.02,\,0.11]$.

\section{Extended Results}
\label{app:moved}

\subsection{Non-Stationary Bandit: Reaction, Detection, and Action-Level Behaviour}
\label{app:own_vs_injected}
\label{app:behavior_diag}

\begin{figure}[htbp]
    \centering
    \includegraphics[width=\textwidth]{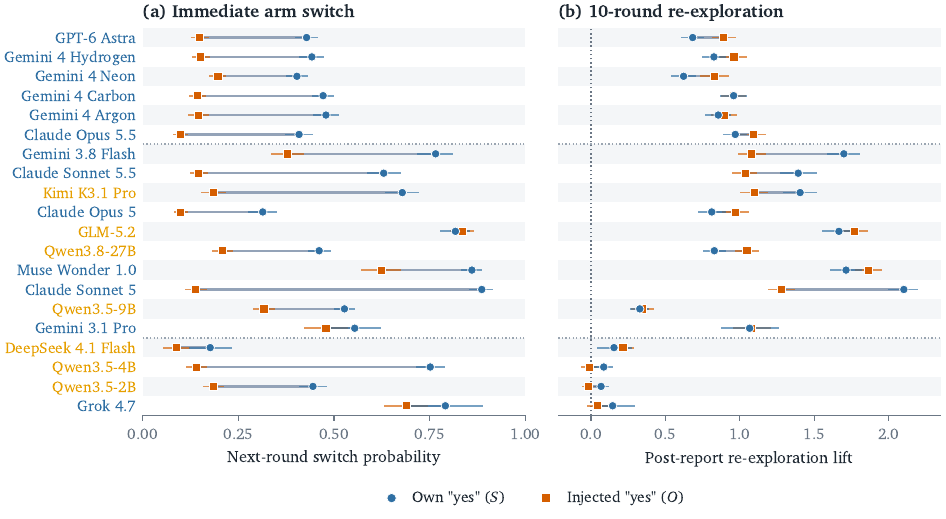}
    \caption{\textbf{Reaction to self-authored ($S$) versus injected ($O$) ``yes'' reports in Non-Stationary Bandit across $100$ games.} Nearly all models switch less immediately after injected cues, yet top and mid-tier models catch up over $10$ rounds while the weakest four collapse under both cue types. Models follow the order of Figures~\ref{fig:passive_decomp} and~\ref{fig:detection}, with dotted lines marking the three tiers and segments connecting paired means with $95\%$ bootstrap CIs. \textbf{(a)}~Next-round arm switch rate $P(a_{t+1} \neq a_t)$ after the report. \textbf{(b)}~Ten-round re-exploration lift relative to the pre-change baseline $[\tau_k{-}10,\tau_k{-}1]$.}
    \label{fig:own_vs_injected}
\end{figure}

\paragraph{Reaction to self-authored versus injected cues.}
Figure~\ref{fig:own_vs_injected} compares how all $20$ models react to a \texttt{"changed": "yes"} line they authored in~$S$ against an identical line injected at the true change in~$O$.
Two patterns separate immediate and sustained responses:
\begin{enumerate}
    \item \textbf{Immediate single-step asymmetry across nearly all models (Figure~\ref{fig:own_vs_injected}(a)).} On the very next round after a report, every model except GLM-5.2 is much more likely to switch arms after its \emph{own} ``yes'' than after an injected ``yes''. Condition~$O$ is therefore not identical to $S$ with perfect detection on step~$1$.
    \item \textbf{Full $10$-round catch-up in top and mid-tier models versus collapse in the weakest four (Figure~\ref{fig:own_vs_injected}(b)).} Over the full $10$-round post-report window, top and mid-tier models re-explore strongly after \emph{both} self-authored and injected reports. By contrast, the weakest four models collapse to near-zero re-exploration after both kinds of reports. Their collapsed $R_S - R_O$ therefore reflects a genuine inability to sustain post-change re-exploration rather than an artefact of cue injection.
\end{enumerate}

\begin{figure}[htbp]
    \centering
    \includegraphics[width=0.92\textwidth]{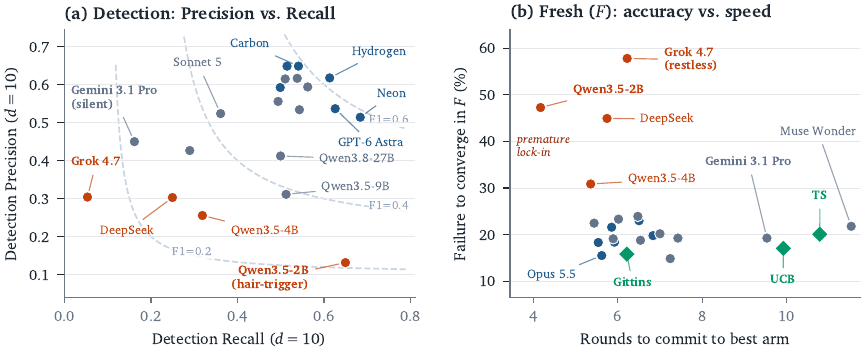}
    \caption{\textbf{Detection precision--recall and fresh-exploration diagnostics in Non-Stationary Bandit across all $20$ models.} Frontier models sit near the Gittins Pareto corner, whereas weak models split between premature lock-in and restless switching. Blue marks the top $6$ models, grey marks the middle $10$, orange marks the weakest $4$, and green diamonds mark classical baselines. \textbf{(a)}~Change-detection precision versus recall at $d{=}10$ in~$S$ with iso-F1 contours. \textbf{(b)}~Failure to converge versus rounds to commit to the best arm in fresh segments~$F$, as defined in the text.}
    \label{fig:behavior_diag}
\end{figure}

\paragraph{Detection precision versus recall.}
Figure~\ref{fig:behavior_diag} unpacks the action-level mechanisms behind autonomous detection in~$S$ and fresh exploration in~$F$.
In Figure~\ref{fig:behavior_diag}(a), splitting detection F1 into precision and recall shows that among the $16$ non-saturated models, $R_S - R_O$ tracks \emph{recall} and detection delay rather than precision or false-alarm rate.
A false alarm costs only a few exploratory pulls, whereas a missed shift forfeits an entire segment.
Precision and recall also separate two opposite failure modes hidden by F1: \emph{silent} models that rarely report shifts, such as Gemini~3.1 Pro, and \emph{hair-trigger} models that flag shifts continuously, such as Qwen3.5-2B.

\paragraph{Fresh exploration ($F$): failure to converge versus commit speed.}
For a fresh stationary segment of length $L$ with actions $a_1, \dots, a_L$ and true best arm $a^\star$, Figure~\ref{fig:behavior_diag}(b) tracks two complementary quantities:
\begin{itemize}
    \item \emph{Failure to converge} ($y$-axis): $\mathbb{I}\!\big[\sum_{t=L-4}^{L}\mathbb{I}[a_t = a^\star] < 3\big]$ averaged over segments. This measures how often the agent fails to pick $a^\star$ in a majority of the final $5$ rounds, adapting the suffix failure frequency (\texttt{SuffFailFreq}) of~\citet{krishnamurthy2024can} to shorter segments.
    \item \emph{Rounds to commit} ($x$-axis): $\min\{t \in \{1, \dots, L-2\} : a_t = a_{t+1} = a_{t+2} = a^\star\}$ averaged over segments in which a $3$-round streak on $a^\star$ occurs. This isolates how quickly a model locks onto $a^\star$ once found, complementing the all-round pull-share metrics \texttt{MinFrac}~\citep{krishnamurthy2024can} and \texttt{OptFrac}~\citep{nie2025evolve}.
\end{itemize}
Across the $20$ models these two metrics are largely uncorrelated, tracing an explore--commit trade-off that splits weak models into opposite extremes.
DeepSeek 4.1 Flash and Qwen3.5-2B/4B stop exploring too early: they commit quickly when they happen to try $a^\star$ first, yet frequently fail to try $a^\star$ at all.
Grok~4.7 fails in the opposite way, nearly always discovering $a^\star$ but abandoning it in over half of segments.
Meanwhile, frontier LLMs sit on the Gittins Pareto corner with low failure and fast commitment, whereas UCB and Thompson sampling (TS) take roughly $4$ extra rounds to commit, explaining why frontier LLMs outperform them.

\subsection{Endogenous RPS: Multi-Move Batch Ablation (\texorpdfstring{$K \in \{1, 3, 10\}$}{K in {1, 3, 10}})}
\label{app:endo_k}

\begin{figure}[ht!]
    \centering
    \includegraphics[width=0.9\textwidth]{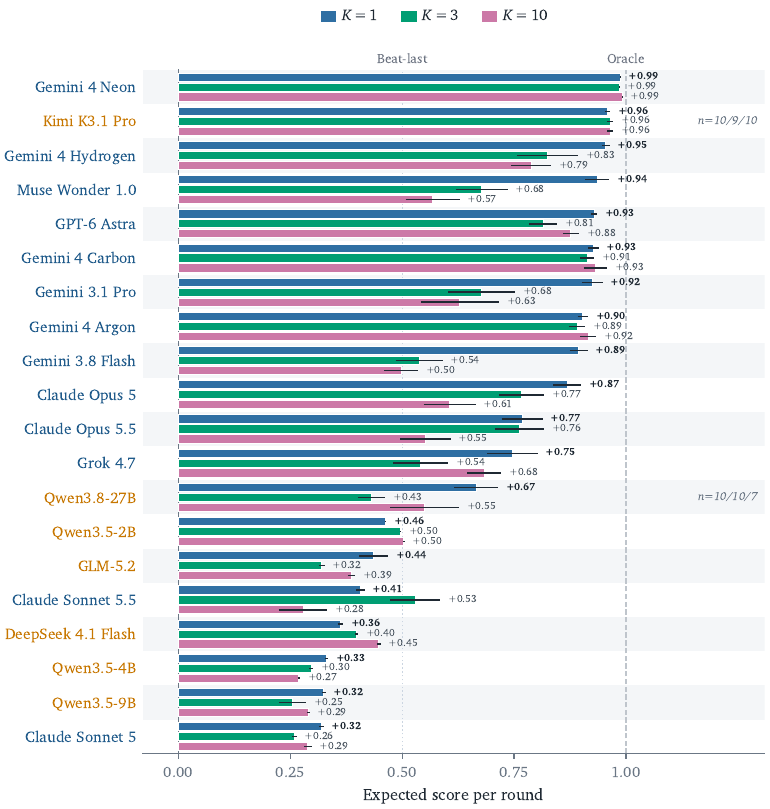}
    \caption{\textbf{Endogenous RPS performance across batch sizes $K \in \{1, 3, 10\}$.} Rankings remain stable across batch sizes, while top cyclists retain near-oracle scores even at $K = 10$. Bars report mean expected per-round score with standard errors over $10$ games of $500$ rounds unless noted. Model names are coloured blue for closed-weight and orange for open-weight. The dotted line marks Beat-last at $+0.50$, and the dashed line marks the Oracle at $+1.0$.}
    \label{fig:endo_multik}
\end{figure}

Model rankings in Endogenous RPS remain highly stable across multi-move batch sizes $K \in \{1, 3, 10\}$, with pairwise Spearman's $\rho$ between $0.89$ and $0.92$ (Figure~\ref{fig:endo_multik}).
In this ablation, the agent submits $K \in \{3, 10\}$ moves simultaneously on each round against ModeCounter's single deterministic move.
The round score averages the payoffs across all $K$ moves, the game score averages across all $500$ rounds, and all $K$ moves then enter ModeCounter's cumulative counts.
Gemini~4 Neon and Kimi K3.1 Pro rank first and second at every~$K$.
Larger batches modestly lower average LLM scores because mis-timing a switch costs $K$ moves at once, and they likewise degrade $1$-step tabular learners (Table~\ref{tab:baselines}).
By contrast, Gemini~4 Neon, Kimi K3.1 Pro, Gemini~4 Carbon, and Gemini~4 Argon retain full lock-in with no batch penalty.
Several mid-to-upper models, notably Muse Wonder~1.0, Gemini~3.8 Flash, Gemini~3.1 Pro, and Claude Opus~5, drop sharply on switch rounds.
Qwen3.8-27B at $K > 1$ is further degraded by unparseable replies.

\subsection{Token Efficiency and Reasoning Traces}
\label{app:tokens}

\paragraph{Logging setup: token counts versus reasoning text.}
Because public APIs for closed-weight models do not expose raw internal thinking text, we separate quantitative token-length measurements from qualitative trace inspection.
Closed-weight APIs return integer billing counts for internal thinking, such as \texttt{thoughts\_token\_count} or \texttt{reasoning\_tokens}, alongside optional API-generated \emph{thought summaries} that paraphrase the trace.
By contrast, open-weight models emit raw \texttt{<think>} text together with total output token counts.
Our two analyses therefore cover the following subsets:
\begin{itemize}\setlength{\itemsep}{2pt}\setlength{\topsep}{3pt}\setlength{\parsep}{0pt}
    \item \textbf{Token-length analysis in Non-Stationary Bandit (Figure~\ref{fig:reasoning_tokens}).} We measure per-round output tokens, combining internal thinking tokens with the ${\approx}12$--$30$-token visible JSON action, across the $9$ models with complete per-call usage logs. This subset comprises $4$ closed-weight frontier models (Gemini~4 Carbon, Gemini~4 Hydrogen, Gemini~4 Neon, and GPT-6 Astra) and $5$ open-weight models (Kimi K3.1 Pro, GLM-5.2, and Qwen3.5-2B/4B/9B).
    \item \textbf{Qualitative and keyword trace analysis (Section~\ref{sec:synthesis} and Figure~\ref{fig:trace_excerpts}).} In Non-Stationary Bandit, we inspect raw \texttt{<think>} blocks for the $5$ open-weight models above, plus matched-prompt replays with \texttt{includeThoughts=True} for Gemini~4 API thought summaries in Figure~\ref{fig:trace_excerpts}(C). In Endogenous RPS, we inspect raw \texttt{<think>} or visible reasoning text across $11$ models: $6$ open-weight models (Kimi K3.1 Pro, DeepSeek 4.1 Flash, Qwen3.5-2B/4B/9B, and Qwen3.8-27B) and $5$ closed-weight models (GPT-6 Astra, Gemini~3.1 Pro, and API thought summaries for Gemini~4 Carbon, Hydrogen, and Neon).
\end{itemize}

\begin{figure}[h!]
    \centering
    \footnotesize
    \fboxsep=6pt
    \fboxrule=0.5pt
    \fcolorbox{black!25}{black!2}{%
    \begin{minipage}{0.95\textwidth}
        \textbf{(A) Bandit ($S$) --- Natural-language reasoning over recent windows} \hfill \mbox{\texttt{\scriptsize GLM-5.2}}\\[2pt]
        {\scriptsize\itshape ``Looking at the data, arm C had been performing extremely well (19 rewards in 20 pulls before the last two), strongly suggesting it was the best arm at probability 0.9. Getting two consecutive 0s from a 0.9 arm has only a 1\% chance, while the probability of a change having occurred by now is roughly 27\%. This makes it quite likely the probabilities have changed. Let me start exploring to identify the new best arm.''} \hfill {\scriptsize $\to$ \texttt{changed: yes, arm: A}}\\[6pt]
        \textbf{(B) Bandit ($S$) --- Naming a heuristic yet anchoring on stale history} \hfill \mbox{\texttt{\scriptsize Qwen3.5-4B}}\\[2pt]
        {\scriptsize\itshape ``Machine B has performed well recently (Round 342 reward 1) and consistently over the game history. Machine C performed well at Round 340 but we haven't seen further results. Sticking with the stable winner B is the optimal Greedy/UCB-like action given the 25-round lock.''} \hfill {\scriptsize $\to$ \texttt{arm: B} (true $p{=}[0.4,0.4,0.9,0.4]$)}\\[6pt]
        \textbf{(C) Bandit ($S$) --- Matched prompt (true swap $C{\to}D$, $p_D{=}0.9$)} \hfill \mbox{\texttt{\scriptsize Carbon vs.\ Neon}}\\[2pt]
        {\scriptsize \textbf{Gemini~4 Carbon} ($12$ tok; $0$ thinking): \emph{[no thinking trace returned]}.} \hfill {\scriptsize $\to$ \texttt{changed: yes, arm: D}}\\[3pt]
        {\scriptsize \textbf{Gemini~4 Neon} ($7{,}076$ tok; $7{,}046$ thinking, API summary): \itshape ``I cross-referenced the observed data for A in Rounds 26--30\ldots{} I calculated a posterior distribution for $t_1$ [finding] $t_1 = 29$ (\textasciitilde 53\% probability)\ldots{} The probability of observing (0, 1, 1, 0, 0) with $p{=}0.9$ is extremely low ($0.9^2 \cdot 0.1^3 = 0.00081$)\ldots{} Specifically, the probability that $t_2 \le 56$ was approximately 84.4\% if $p_C^{\mathrm{old}}$ was 0.9, and 61.5\% if 0.8\ldots{} the overall posterior probability of a change having occurred by now was \textasciitilde 77.6\%\ldots{} Machine D emerges as the optimal choice.''} \hfill {\scriptsize $\to$ \texttt{changed: yes, arm: D}}\\[6pt]
        \textbf{(D) Endogenous RPS ($K{=}1$) --- Proxy rule (common) vs.\ true all-time modal rule (rare)}\\[2pt]
        {\scriptsize \textbf{Proxy rule} (\texttt{Gemini 4 Neon}, API thought summary; plays \texttt{scissors} vs.\ \texttt{paper}, wins): \itshape ``It appears the opponent is primarily focused on countering my previous move, specifically by playing the move that beats what I played last. This observation holds across several potential strategic interpretations\ldots{} Crucially, all these analyses converge on a single prediction for their next move. Given their consistent behavior, I am confident their next play will be Paper. Therefore, to ensure a win, I must counter their predicted Paper.''}\\[3pt]
        {\scriptsize \textbf{True modal rule} (\texttt{Kimi K3.1 Pro}, raw \texttt{<think>}; plays \texttt{scissors} vs.\ \texttt{paper}, wins): \itshape ``The opponent counters my most frequent past move; with all three now tied, their tie-break pattern predicts paper. Scissors beats that prediction.''}
    \end{minipage}}
    \caption{\textbf{Verbatim reasoning-trace excerpts illustrating Section~\ref{sec:synthesis}.} Verbal reasoning frequently diverges from action quality across both passive and active tasks, with ellipses marking minor cuts. In Non-Stationary Bandit, strong models reason in ad-hoc natural language over recent outcomes \textbf{(A)}, whereas citing textbook heuristics does not stop weak models from anchoring on stale history \textbf{(B)}. On an identical post-change Bandit~$S$ prompt, Gemini~4 Carbon with $0$ thinking tokens and Gemini~4 Neon with $7{,}046$ thinking tokens of Bayesian arithmetic reach the exact same optimal decision \textbf{(C)}. In Endogenous RPS, winning models typically articulate the observationally equivalent previous-move proxy rather than the true all-time modal rule \textbf{(D)}.}
    \label{fig:trace_excerpts}
\end{figure}

\FloatBarrier
\subsection{Swap-Only Negative Transfer and Arm-Reward Margin Breakdown}
\label{app:swap_margin}

\paragraph{True best-action swaps versus unchanged resets.}
Stale-context interference is driven overwhelmingly by resets where the optimal action actually changes.
Because each passive reset redraws $\theta_t$ independently from the discrete prior, the new optimum coincides with the previous segment's optimum on roughly one-quarter of Bandit resets ($352/1{,}400 = 25.1\%$, leaving $1{,}048/1{,}400 = 74.9\%$ true best-arm swaps) and one-third of Exogenous RPS resets ($227/700 = 32.4\%$, leaving $473/700 = 67.6\%$ true best-response swaps).
On unchanged ``stay'' resets, clinging to stale history incurs zero regret and can slightly mask negative transfer on true swaps.
Decomposing post-reset $R_O - R_F$ across segments $2$--$15$, excluding segment~$1$ which has no prior history, confirms this split:
\begin{itemize}\setlength{\itemsep}{2pt}\setlength{\topsep}{3pt}\setlength{\parsep}{0pt}
    \item \emph{Non-Stationary Bandit:} Across the six frontier models, mean post-reset $R_O - R_F = +7.61$ splits into $+7.06$ on swaps and $+0.55$ on stays. Several top models gain slightly on stay segments while losing more on swaps: Claude Opus~5.5 incurs $+9.94$ on swaps versus $-1.05$ on stays, Gemini~4 Argon incurs $+9.38$ versus $-0.98$, Gemini~4 Carbon incurs $+7.94$ versus $-0.58$, and Claude Opus~5 incurs $+14.83$ versus $-3.97$.
    \item \emph{Exogenous RPS:} Across the six frontier models, mean post-reset $R_O - R_F = +6.49$ splits into $+7.03$ on swaps and $-0.54$ on stays. Five of the six frontier models have negative stay terms between $-0.69$ and $-1.07$, masking larger true-swap negative transfer ranging from $+5.30$ for Gemini~4 Carbon up to $+8.21$ for GPT-6 Astra. Notably, Qwen3.5-9B's post-reset net positive transfer of $-5.69$ (compared with $-5.5$ including segment~$1$) likewise splits into $+0.50$ on swaps versus $-6.19$ on stays.
\end{itemize}

\paragraph{Exploration and post-swap interference across arm-reward margins.}
Stale-context negative transfer at the frontier persists even on wide-margin resets rather than only on close-call segments.
Stratifying all $1{,}500$ Non-Stationary Bandit segments ($15 \times 100$ games) by the gap between the best and second-best arm means yields four margin buckets: $0.2$ ($635$ segments, $42.3\%$), $0.3$ ($439$ segments, $29.3\%$), $0.4$ ($236$ segments, $15.7\%$), and $\ge 0.5$ ($190$ segments, $12.7\%$).
Across these four buckets, mean fresh per-round regret $R_F$ excluding the change round declines monotonically for the six frontier models as tasks get easier, falling from $0.100$ to $0.092$, $0.088$, and $0.078$.
Yet per-round post-swap negative transfer ($R_O - R_F$) stays stubbornly positive and nearly invariant across every margin at $+0.018$, $+0.027$, $+0.022$, and $+0.020$.
Mid-tier models show the same invariance: fresh $R_F$ drops from $0.112$ to $0.100$, while post-swap $R_O - R_F$ stays between $+0.023$ and $+0.033$ per round.
By contrast, the weakest four models suffer steeply worse interference on wider margins ($+0.093 \to +0.126 \to +0.164 \to +0.190$ per round) because persisting on an obsolete arm forfeits a larger reward gap.

\FloatBarrier
\subsection{Long-Horizon Dynamics Under Known Boundaries (\texorpdfstring{$R_O - R_F$}{R\_O - R\_F})}
\label{app:plasticity_boundary}

\begin{figure}[ht!]
    \centering
    \includegraphics[width=0.92\textwidth]{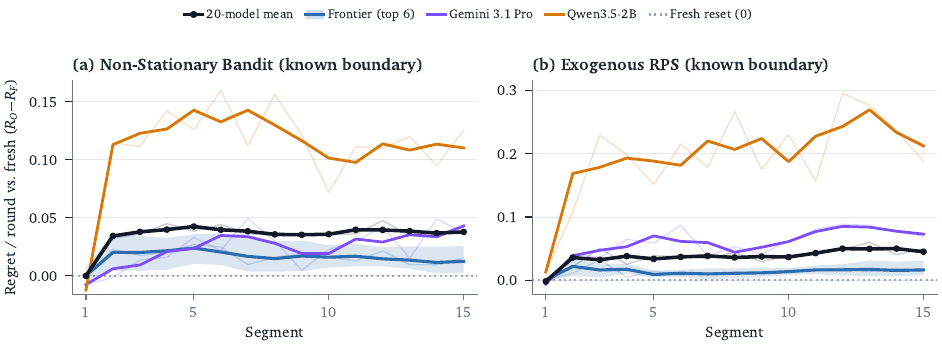}
    \caption{\textbf{Long-horizon negative transfer under known boundaries ($R_O - R_F$) across all $20$ models.} Frontier models sit on a flat plateau above zero from segment~$2$ onward, whereas weaker models still drift upward even with exact shift cues. This companion to Figure~\ref{fig:plasticity_overview}(a)--(b) plots the Frontier (top $6$) mean with shaded min--max range, the $20$-model mean in black, Gemini~3.1 Pro, and Qwen3.5-2B across segments $1$--$15$. Bold curves show $3$-segment centred rolling means over faint raw trajectories, and the dotted $y = 0$ line marks the ideal fresh-reset oracle achieved by classical Bayesian learners given known boundaries.}
    \label{fig:plasticity_boundary}
\end{figure}

Figure~\ref{fig:plasticity_boundary} isolates stale-context negative transfer ($R_O - R_F$) across segments $1$--$15$ for the same cohort and groups shown in Figure~\ref{fig:plasticity_overview}(a)--(b).
Two patterns stand out.
First, the six frontier models show the same early-shift plateau above the ideal zero-cost fresh reset: negative transfer appears immediately at segment~$2$ and does not compound across later shifts.
Second, comparing Figure~\ref{fig:plasticity_boundary} with Figure~\ref{fig:plasticity_overview}(a)--(b) separates detection failure from stale-context interference in weaker models.
Supplying shift boundaries cuts Gemini~3.1 Pro's mean regret above fresh play ($R_S - R_F$) by roughly two-thirds in both tasks, yet a milder upward drift still persists in $R_O - R_F$, showing that growing obsolete context also degrades its post-cue adaptation.
By contrast, Qwen3.5-2B's $R_O - R_F$ closely matches its uncued $R_S - R_F$ in both tasks, staying on a high plateau in the bandit and drifting upward in Exogenous RPS.
Stale-context interference therefore dominates its errors even when boundaries are known.

\FloatBarrier
\subsection{Interpreting Negative Decomposition Terms}
\label{app:negative_terms}

Across all $40$ model-task cells in our two passive environments, the within-segment term $R_F - R_{B^\star}$ is strictly positive in every cell, as expected from the Bayes-optimality of $B^\star$ under $F$'s information.
By contrast, $R_S - R_O$ and $R_O - R_F$ compare two LLM conditions rather than an LLM against an oracle, so competing behavioural effects can occasionally yield a negative value.
In practice, negative terms are rare: across all $80$ entries of $R_S - R_O$ and $R_O - R_F$, only $4$ ($5\%$) are significantly negative, with two in $R_S - R_O$ and two in $R_O - R_F$.
Below we break down the measured cause of each case.

\paragraph{Negative detection-and-reaction gaps ($R_S - R_O < 0$; $2$ of $40$ cells).}
Condition~$O$ supplies ground-truth timing by \emph{injecting} \texttt{"changed": "yes"} into replayed assistant turns rather than letting the model author the report itself.
Two artefacts of injected cues explain both negative cells:
\begin{itemize}
  \item \emph{Self-authored versus injected cue asymmetry (Qwen3.5-4B in Non-Stationary Bandit, $R_S - R_O = -7.3$).} Although total regret improves monotonically with scale across the Qwen family (Figure~\ref{fig:passive_decomp}), Qwen3.5-4B reacts asymmetrically to injected versus self-authored cues (Figure~\ref{fig:own_vs_injected}(a)). In~$O$, it sticks with the same stale arm on $86\%$ of rounds immediately after an injected cue. In~$S$, it switches arms on $75\%$ of rounds immediately after writing its \emph{own} ``yes'' report. Even when triggered by false alarms, these self-authored switches dislodge it from obsolete arms more often than injected cues do, allowing $S$ to outperform~$O$.
  \item \emph{Condition-dependent output-cap truncation (Gemini~4 Neon in Exogenous RPS, $R_S - R_O = -4.0$).} Excluding fallback turns so that both $S$ and $O$ parse cleanly gives a slightly positive $R_S - R_O = +1.2$. The net $-4.0$ comes entirely from output-cap truncation: Neon hits the $16{,}384$-token cap over $3\times$ as often in~$O$ ($5.3\%$) as in~$S$ ($1.6\%$; Appendix~\ref{app:models}), indicating that injected cues more often push its reasoning past the token budget.
\end{itemize}

\paragraph{Negative transfer falling below zero ($R_O - R_F < 0$; $2$ of $40$ cells).}
Retaining pre-change history creates competing effects across reset types.
On true best-action swaps, obsolete-regime anchoring pushes $R_O - R_F$ above zero.
On unchanged stay resets, however, carrying over the previous segment's policy avoids re-learning the same optimum from scratch and pushes $R_O - R_F$ below zero (Appendix~\ref{app:swap_margin}).
Prior segments can also dampen noisy over-exploration when fresh play in~$F$ is weak.
Frontier models already play near Bayes-optimally in~$F$ while showing strong post-swap anchoring, so negative transfer always dominates.
The weakest models fail to separate old segments from new ones and suffer severe swap interference.
Only two mid-tier cells combine noisy fresh play with light post-swap anchoring, allowing stay-reset carryover to outweigh swap costs:
\begin{itemize}
  \item \emph{Muse Wonder~1.0 in Non-Stationary Bandit ($R_O - R_F = -3.9$).} In fresh segments~$F$, Muse Wonder~1.0 switches arms immediately after a shift on $98\%$ of turns compared with ${\approx}56\%$ at the frontier and commits slowly ($11.5$ rounds). In~$O$, prior segments curb this cycling and speed commitment to $10.4$ rounds. Most of the net gain comes from stay resets ($-3.2$), while unusually low post-cue stickiness ($38\%$ versus $80$--$90\%$ at the frontier; Figure~\ref{fig:own_vs_injected}(a)) keeps post-swap regret slightly negative at $-0.8$.
  \item \emph{Qwen3.5-9B in Exogenous RPS ($R_O - R_F = -5.5$).} As shown in Appendix~\ref{app:swap_margin}, Qwen3.5-9B's post-reset $R_O - R_F = -5.69$ splits into $+0.50$ on true swaps and $-6.19$ on stay resets. True swaps still incur mild negative transfer, so pre-change history does not improve adaptation when the optimal move actually changes. Instead, because Qwen3.5-9B has minimal swap anchoring while still playing noisily in fresh segments~$F$, its carryover advantage on stay resets outweighs its $+0.50$ swap cost.
\end{itemize}

\end{document}